\documentclass[10pt,twocolumn,letterpaper]{article}

\usepackage[pagenumbers]{cvpr} %

\newcommand{\egovideo}{\widetilde{I}}
\newcommand{\twoline}[2]{\begin{tabular}[b]{@{}c@{}}#1\\#2\end{tabular}}
\newsavebox{\fitbox}
\newcommand{\fitwidth}[1]{\sbox{\fitbox}{#1}%
  \ifdim\wd\fitbox>\linewidth\resizebox{\linewidth}{!}{\usebox{\fitbox}}\else\usebox{\fitbox}\fi}
\newlength{\figlabW}

\definecolor{cvprblue}{rgb}{0.21,0.49,0.74}
\usepackage[pagebackref,breaklinks,colorlinks,allcolors=cvprblue]{hyperref}
\hypersetup{pdftitle={The Missing Data for Human-Interactive Physical Intelligence: Wearable-Free Human Real2Sim2Real}, pdfauthor={Sookwan Han, Junsu Kim, Sihun Lim, Hoseung Choi, Haeun Ji}}

\def\confName{CVPR}
\def\confYear{2027}

\title{The Missing Data for Human-Interactive Physical Intelligence:\\
Wearable-Free Human Real2Sim2Real}

\author{Sookwan Han \qquad Junsu Kim \qquad Sihun Lim \qquad Hoseung Choi \qquad Haeun Ji\\[0.3em]
Affordance Inc.}

\begin{document}

\twocolumn[{%
\renewcommand\twocolumn[1][]{#1}%
\maketitle
\begin{center}
  \setlength{\figlabW}{\textwidth}
  \begin{minipage}{\textwidth}
  {\raggedright\scriptsize\textbf{(a) Real: Wearable-Free Human Real-to-Sim Provides Interactive Action Supervision}\par}
  \vspace{1pt}
  \includegraphics[width=\linewidth]{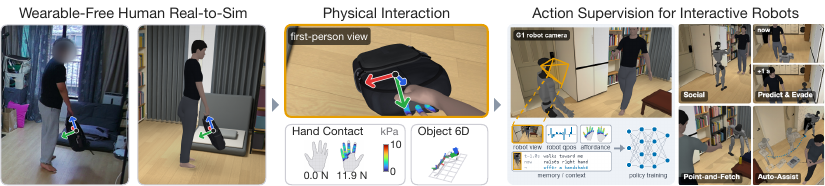}\par
  {\centering\scriptsize $\blacktriangledown$\,\textbf{Real to Sim}\,$\blacktriangledown$\par}
  {\raggedright\scriptsize\textbf{(b) Sim: A Simulated Humanoid Fetches and Greets with the Recorded People}\par}
  \vspace{1pt}
  \begin{minipage}[t]{0.502\linewidth}
    {\centering\includegraphics[height=0.0203\figlabW]{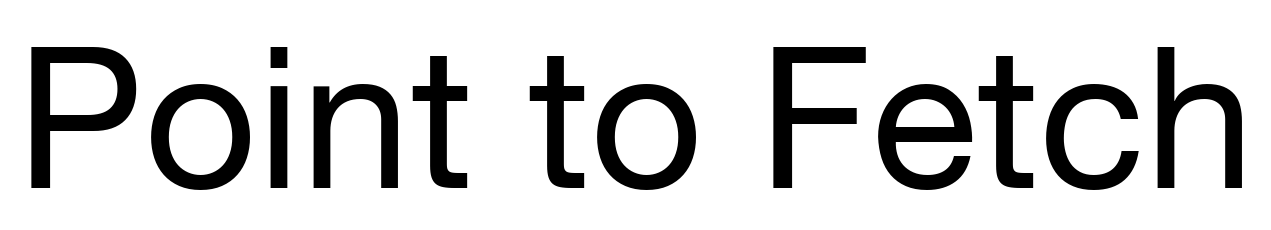}\par}\vspace{1pt}
    \includegraphics[height=0.119\figlabW]{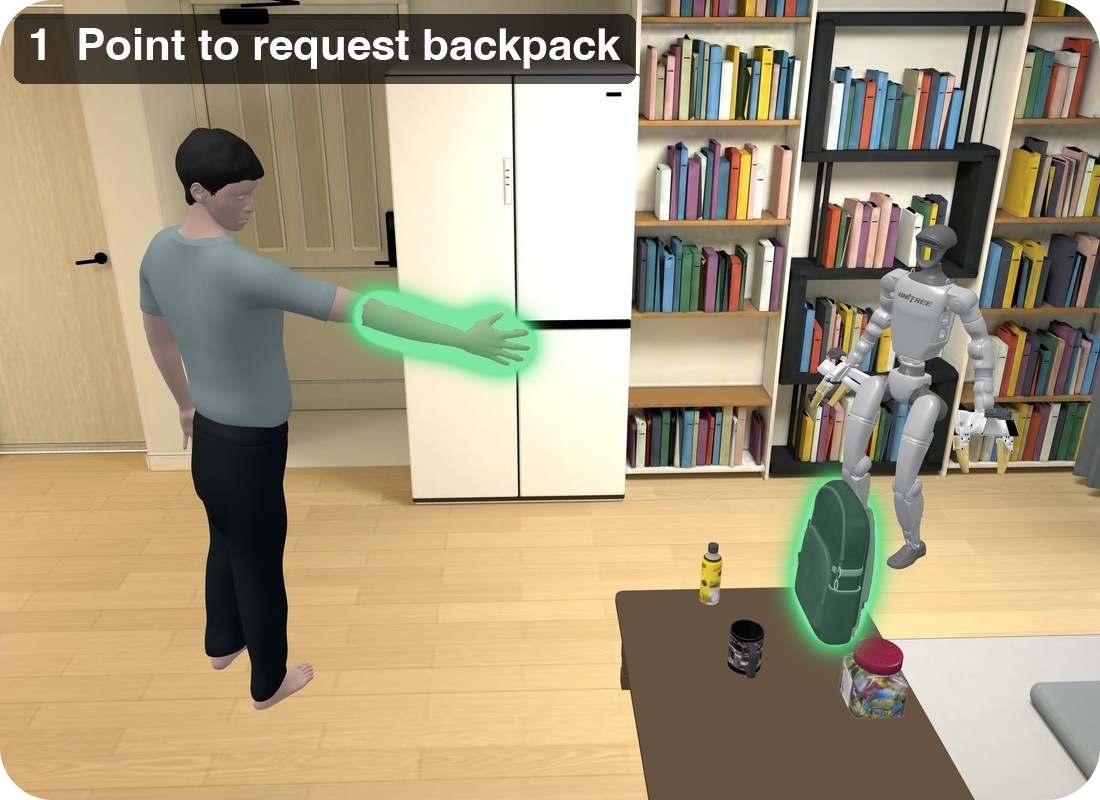}\hfill
    \includegraphics[height=0.119\figlabW]{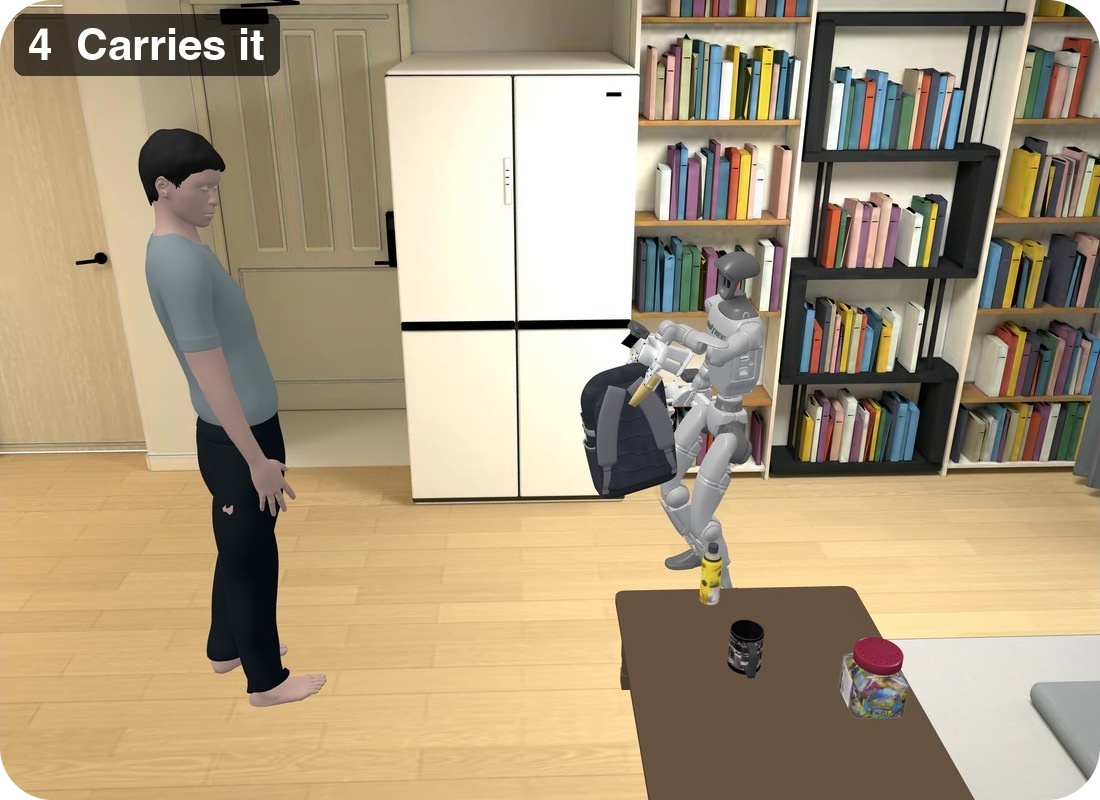}\hfill
    \includegraphics[height=0.119\figlabW]{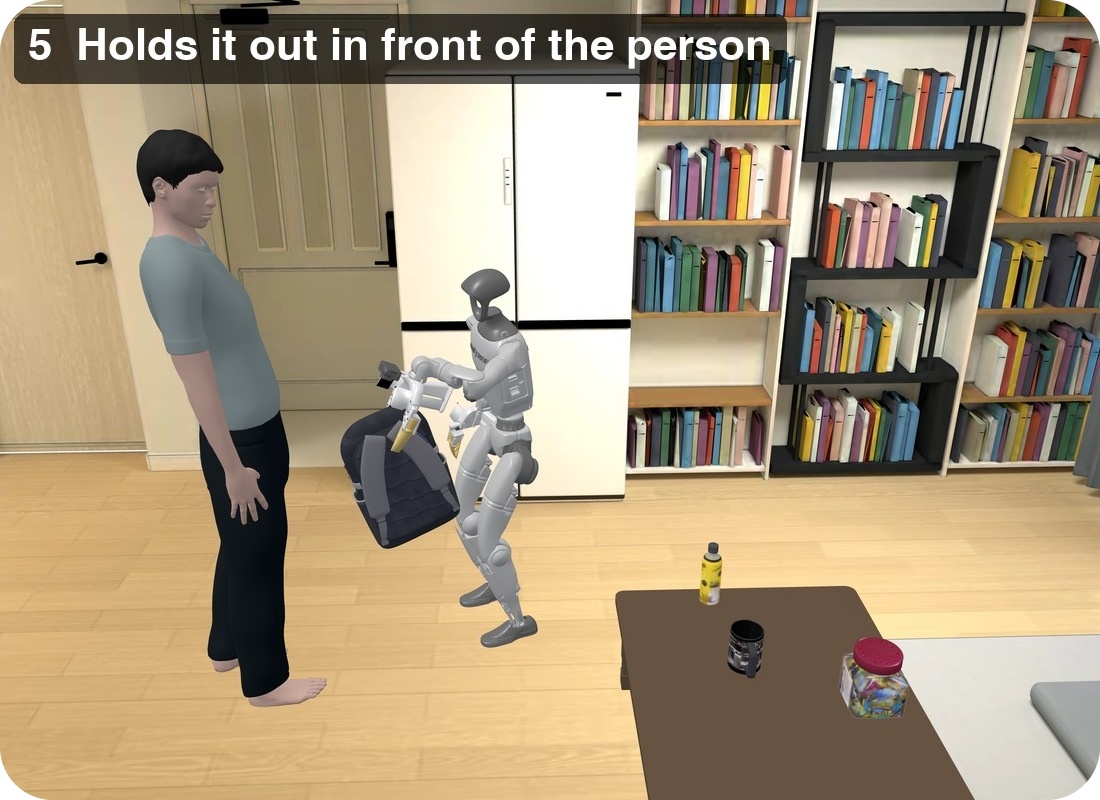}
  \end{minipage}\hfill
  \begin{minipage}[t]{0.488\linewidth}
    {\centering\includegraphics[height=0.0203\figlabW]{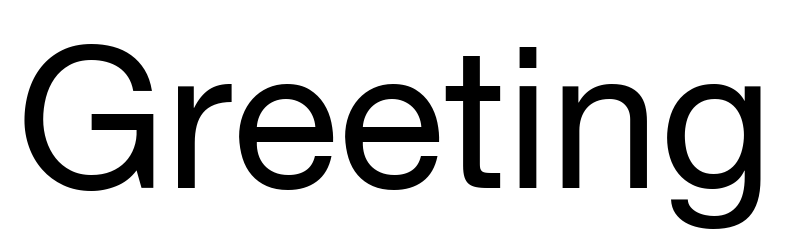}\par}\vspace{1pt}
    \includegraphics[height=0.119\figlabW]{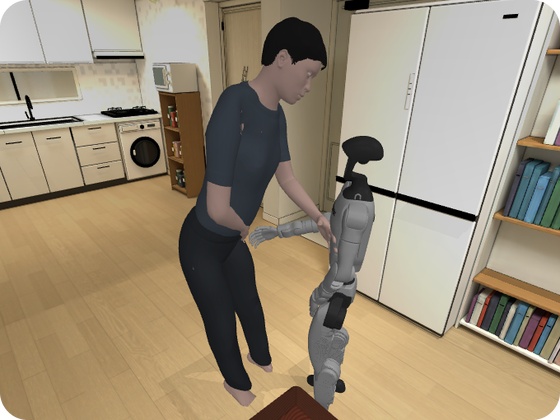}\hfill
    \includegraphics[height=0.119\figlabW]{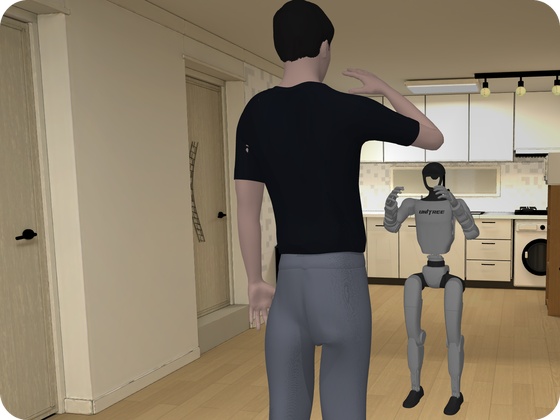}\hfill
    \includegraphics[height=0.119\figlabW]{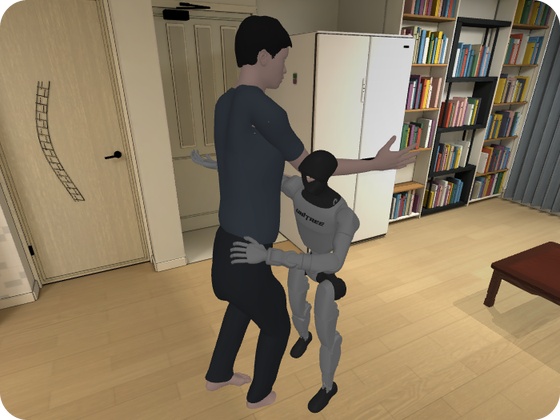}
  \end{minipage}\par
  {\raggedright\scriptsize\textbf{(c) Real: A Physical Humanoid with a Live Person}\par}
  \vspace{1pt}
  \begin{minipage}[t]{0.502\linewidth}
    {\centering\includegraphics[height=0.0203\figlabW]{figures/lab_point_to_fetch.png}\par}\vspace{1pt}
    \includegraphics[height=0.159\figlabW]{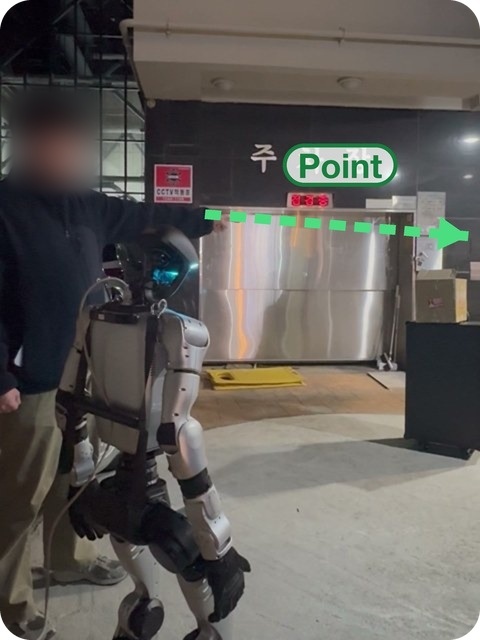}\hfill
    \includegraphics[height=0.159\figlabW]{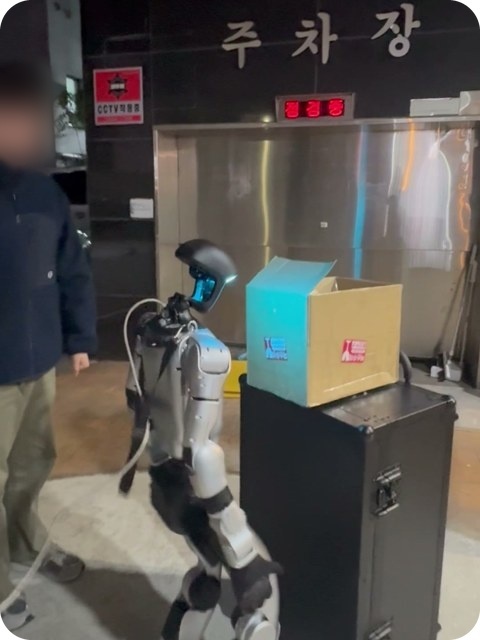}\hfill
    \includegraphics[height=0.159\figlabW]{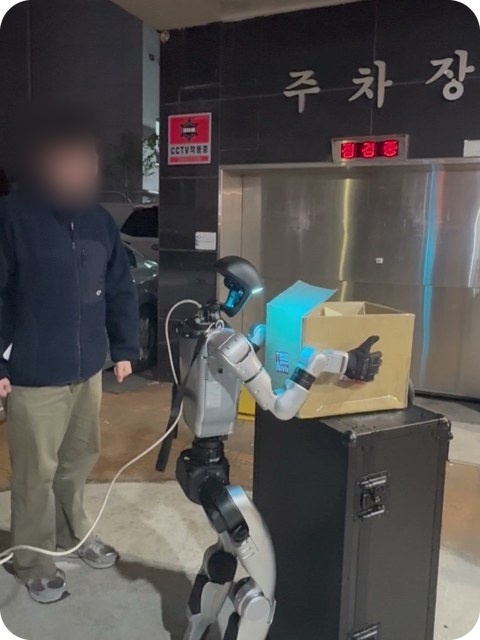}\hfill
    \includegraphics[height=0.159\figlabW]{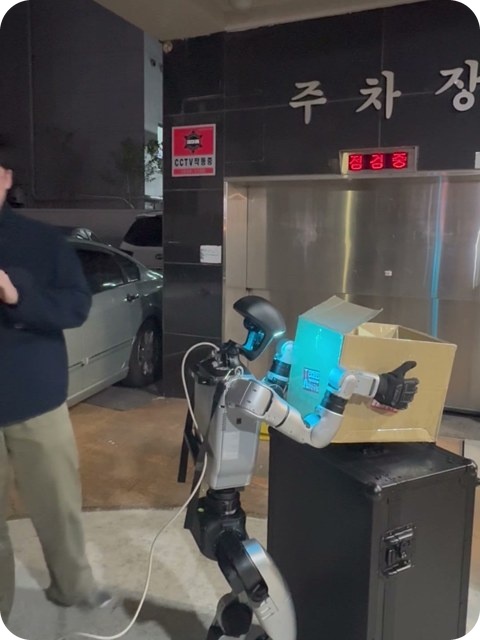}
  \end{minipage}\hfill
  \begin{minipage}[t]{0.488\linewidth}
    {\centering\includegraphics[height=0.0203\figlabW]{figures/lab_greeting.png}\par}\vspace{1pt}
    \includegraphics[height=0.159\figlabW]{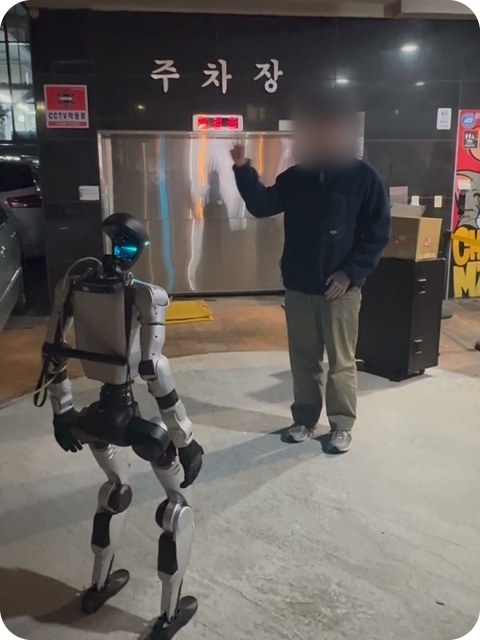}\hfill
    \includegraphics[height=0.159\figlabW]{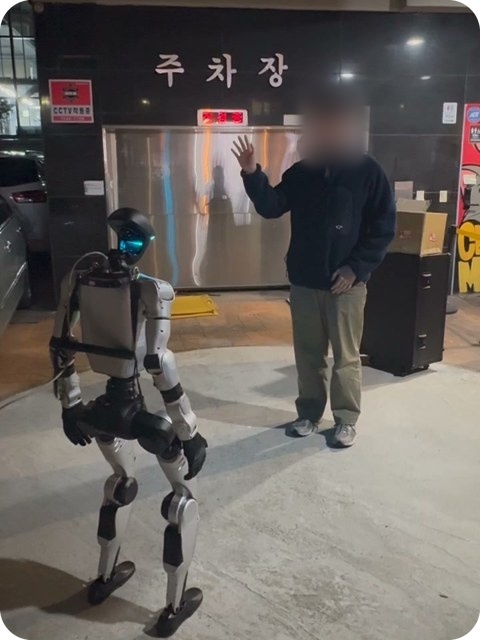}\hfill
    \includegraphics[height=0.159\figlabW]{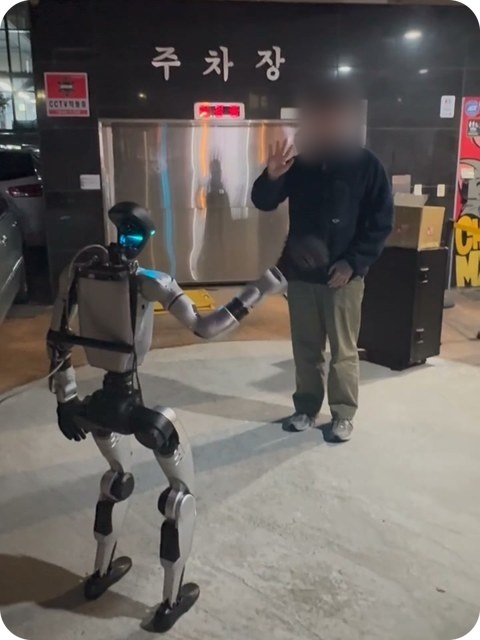}\hfill
    \includegraphics[height=0.159\figlabW]{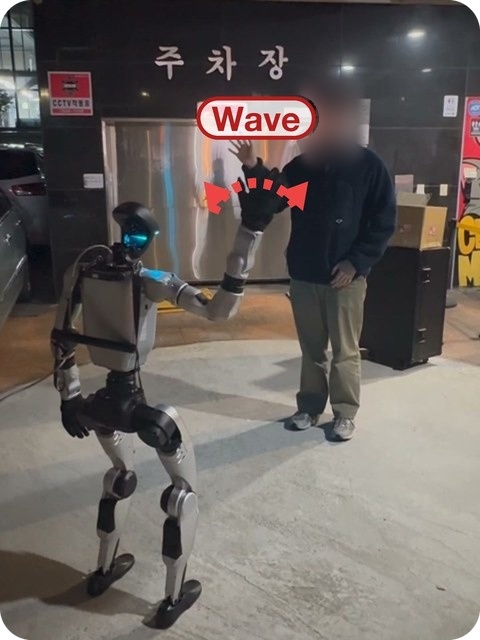}
  \end{minipage}
  \captionof{figure}{\textbf{Wearable-free capture supplies the missing natural interaction data.} (a) Room cameras record a person handling a backpack without any gadgets (left), and we recreate both in a simulated twin with each hand's contact force, tested in \cref{sec:exp-twin}, and the person's first-person view (middle); the twin renders a robot's camera view and places a simulated humanoid among recorded people in the four two-person tasks (right: Social, Predict \& Evade, Point-and-Fetch and Auto-Assist are greeting, make way, point to fetch and drop and decide). (b) In the twin, a simulated Unitree G1 humanoid, run by a scripted controller, fetches the backpack that a replayed person points at (green) and plays recorded handshake, wave and hug gestures, retargeted to its joints, with replayed people. (c) In a building that no recording saw, a physical Unitree G1 runs the same policy, reads a live person from its head camera, picks up the box the person points at in 2 of 5 trials and greets the person back in 5 of 5.}
  \label{fig:teaser}
  \end{minipage}
\end{center}
\vspace{2pt}

}]

\begin{abstract}
Robots that interact with people need natural interaction data, which records both sides of an interaction together with the actions behind them. Such data is conventionally collected by teleoperating robots or by recording people with head-worn cameras, handheld grippers and gloves, but these devices change how people interact, interrupt long sessions and record only their user. We present Wearable-Free Human Real2Sim2Real, which records people interacting naturally with room cameras and without any gadgets, for sessions as long as 13.8 hours, and recreates everyone present in a physics twin of the room together with the objects they handle. Because every person becomes a posed 3D body in the twin, one recording turns into many, since each person's first-person view and any robot viewpoint can be rendered with the actions behind it and among the objects of other recordings, and the recorded people remain in the twin as partners that a robot is trained and tested against. The twin is accurate on public benchmarks it was never trained on and consistent with physics, and a learner trained only on its renders carries over to real camera frames, where it chooses the named one of four real objects more often than the same learner trained on the room cameras' own video. Because both sides are recorded, the pointing person's 3D arm, reconstructed without any device, predicts which object the partner brought while a learner on pixels stays at chance, and a coding agent writes humanoid controllers that choose the box that people they never met point at, well above chance. On a physical humanoid in a building that no recording saw, the same policy as in the twin greets a live person back in every trial and picks up the box the person points at in two of five.
\end{abstract}

\section{Introduction}
\label{sec:intro}

Robots that share homes with people must do more than move objects, because what they should do depends on the people around them, as when someone points at a box they want, greets the robot, or drops something that they may or may not want back. Learning such interactive physical intelligence requires natural interaction data, which records both sides of an interaction, the person who acts first (the initiator) and the person who responds (the responder), together with the actions behind them. Generative models learn rich knowledge from video, images and 3D data, but such data rarely records the actions behind it, which robots must then recover with inverse dynamics, latent actions or predicted motion~\cite{baker2022vpt,ye2025lapa,du2023unipi,ko2024avdc}.

Robot data that does record actions is conventionally collected by teleoperating robots~\cite{zhao2023aloha,wu2024gello,brohan2023rt1,khazatsky2024droid} or by recording people with head-worn cameras, handheld grippers, gloves and motion-capture suits~\cite{grauman2024egoexo4d,egomimic,chi2024umi,wang2024dexcap,tao2025dexwild,sun2026textile}, but every actor must then wear or operate a device, which limits interaction data in three ways. Devices change how people move and interact, since body-worn cameras change how their wearers behave~\cite{alharbi2018myself} and a handheld gripper replaces the natural hand; they interrupt long-horizon capture because they must be fitted, charged and offloaded; and each device records only its user, so both sides are recorded only if everyone is fitted with one. Room-scale systems record several people without any gadgets~\cite{joo2015panoptic,lee2026omnirobothome,ko2021airact2act}, and recent methods turn one person tracked in video into humanoid motion~\cite{allshire2025videomimic,he2024h2o,fu2024humanplus}, but they give external views or one person's motion, not each person's first-person demonstration with the other side of the interaction around it.

We present Wearable-Free Human Real2Sim2Real (\cref{fig:teaser}), which records people interacting naturally with room cameras and without any gadgets, recreates everyone present in a simulated twin of the room with the objects they handle, and carries what a robot learns in the twin back to real camera frames. Our key insight is that a person recreated as a posed 3D body in a physics twin, rather than kept as pixels, turns one recording into many, since the twin renders it from any viewpoint, from where a robot would stand or from each avatar's eyes as a first-person demonstration, sets the objects of other recordings around the person so a learner sees scenes no camera recorded, pairs every view with the body motion behind it, which supplies actions such as pickup and put-down points, and replays the person as a partner a simulated robot can touch. Because the twin keeps everyone in place, one recording holds both sides of every interaction, and a robot reaches the data as policies trained on the rendered demonstrations or as controllers that a coding agent writes and the replayed people test.

Our contributions are (1) Wearable-Free Human Real2Sim2Real, which records people several at once with room cameras, without any gadgets and for sessions as long as 13.8 hours, and recreates them in a twin of the room that renders any viewpoint with the actions behind it and replays its people as partners for a robot; (2) a validation of the twin's people and first-person cameras on public benchmarks it was never trained on, and of its hands against physics (\cref{sec:exp-twin}); (3) a study showing that views rendered where no camera stood, set among the objects of other recordings, train learners that rise from 32.8\% to 81.8\% as demonstrations grow from 8 to 32, reach 51.8\% on two demonstrators held out from training (17.1\% without an image) and carry over to real camera frames, where they choose among four real objects in 43.9\% against 39.2\% for the same learner trained on the room cameras' own video (\cref{sec:exp-scaling}); (4) two-person recordings that hold both sides of each interaction, in which the initiator's 3D arm, reconstructed without any device, predicts the object that the recorded partner brought in 57.7\% of takes against 32.7\% for the objects alone and chance for a learner on pixels, also in takes that departed from their plan (15 against 4, $p = 0.019$; \cref{sec:exp-social}); and (5) the replayed people as partners that test humanoid controllers written by a coding agent, which choose the box that people they never met point at in 45.8\% of episodes (chance 25\%) and lift it in 26.0\% when written against recorded people (scripted partner: 13.6\%; \cref{sec:exp-sim}), and a physical Unitree G1 that runs the same policy as in the twin in a new building, greeting a live person back in 5 of 5 trials and picking up the box the person points at in 2 of 5.
We will release the face-blurred recordings, the twin, the rendered demonstrations with 3D body and hand tracks, and all code, prompts, controllers and checker.

\section{Related Work}
\label{sec:related}

\paragraph{Actions from action-free data.} VPT labels web videos with an inverse dynamics model trained on few labels~\cite{baker2022vpt}, Genie, LAPA and UniVLA learn latent actions from unlabelled videos~\cite{bruce2024genie,ye2025lapa,bu2025univla}, UniPi, AVDC, Dreamitate and DreamGen turn generated videos into robot actions~\cite{du2023unipi,ko2024avdc,liang2024dreamitate,jang2025dreamgen}, Gen2Act, Track2Act and Im2Flow2Act do the same from generated human videos, point tracks or object flow~\cite{bharadhwaj2024gen2act,bharadhwaj2024track2act,xu2024im2flow2act}, and GR00T N1 and Being-H0 pretrain on human videos or hand motion~\cite{nvidia2025gr00t,luo2025beingh0}. These methods recover actions the data never recorded; we record everyone's 3D motion.

\paragraph{Capturing people without devices.} Panoptic Studio reconstructs interacting groups from 480 views~\cite{joo2015panoptic}, multi-view methods triangulate or regress and track several people across views and time~\cite{dong2019mvpose,tu2020voxelpose,wang2021mvp,zhang2020association,bermuth2025rpt}, body models such as SMPL-X and MHR turn such estimates into meshes~\cite{pavlakos2019smplx,ferguson2025mhr,dong2021shapeaware}, MAMMA nears marker-based accuracy on interacting people without markers~\cite{cuevas2026mamma}, and FreeMan and OpenCap show that inexpensive rigs also work~\cite{wang2024freeman,uhlrich2023opencap}. Other systems capture contact with objects and scenes and close interactions~\cite{bhatnagar2022behave,huang2024intercap,huang2022rich,khirodkar2024harmony4d,wiederhold2023hoh,yin2023hi4d,zhang2024hoim3,liu2024core4d,kim2024parahome}, and OmniRobotHome tracks people and objects with 48 hardware-synchronized cameras in a home and delivers their states to robot controllers in real time~\cite{lee2026omnirobothome}. View synthesis with NeRF, Gaussian splatting and their dynamic variants places a camera anywhere in a captured scene or follows a reconstructed actor~\cite{mildenhall2020nerf,kerbl20233d,xu20244k4d,wu20244dgs,song2023totalrecon,luiten2024dynamic}, EgoSurg renders operating-room staff views from wall-mounted cameras~\cite{zhang2025egosurg}, EgoGen generates egocentric training data from synthetic people moving through 3D scenes~\cite{li2024egogen}, and generative methods synthesize egocentric images or video from external views~\cite{luo2024exo2ego,liu2024exo2egov,cheng2024fourdiff,park2026egoworld,kang2026egox}, mostly evaluated on images or perception rather than robot policies, while VISTA and RoVi-Aug synthesize new camera views of robot demonstrations so that policies hold across camera viewpoints~\cite{tian2024vista,chen2024roviaug}. Where OmniRobotHome delivers live states to a robot's controller and these methods synthesize views of one captured scene, of robot demonstrations or of synthetic people, we place everyone recorded, with the objects they handle, in a physics twin of the room, so that one recording gives each rendered view the actions behind it and the objects of other recordings around it, and replays its people as partners for a humanoid.

\paragraph{Human demonstrations for robot learning.} Egocentric datasets grow by recruiting camera wearers~\cite{grauman2022ego4d,damen2022epic100,grauman2024egoexo4d,pan2023adt}, and in multi-person datasets only those who wear a device get a first-person view~\cite{khirodkar2023egohumans,yang2025egolife,zhang2022egobody,wang2023holoassist}. EgoMimic, EgoBridge, HAT, EgoZero, EMMA and HEAD train manipulators, mobile manipulators and humanoids on egocentric human data~\cite{egomimic,punamiya2025egobridge,qiu2025hat,liu2025egozero,zhu2026emma,chen2025head}, and EgoDex, EgoVerse and EgoScale grow such data to over 20,000 hours~\cite{hoque2026egodex,punamiya2026egoverse,zheng2026egoscale}, all through head-worn cameras, while UMI, DexCap and DexWild use handheld grippers or gloves~\cite{chi2024umi,wang2024dexcap,tao2025dexwild}. Other methods learn from human videos recorded without any gadgets~\cite{wang2023mimicplay,haldar2025pointpolicy,chen2026videomanip}, overlay a rendered robot on human images~\cite{lepert2025phantom,lepert2026masquerade} or convert viewpoints~\cite{freeman2026warped,basak2026exo2egopolicy}. VideoMimic turns one person's video into a humanoid policy through real-to-sim-to-real~\cite{allshire2025videomimic}, H2O and HumanPlus drive a humanoid from a person tracked by one RGB camera~\cite{he2024h2o,fu2024humanplus}, and RialTo makes imitation policies robust with reinforcement learning in a twin of a real scene~\cite{torne2024rialto}. Where these methods learn one person's demonstration at a time, our recordings render everyone present from their own eyes or a robot's view with the actions behind them.

\paragraph{Learning, testing and writing responses to people.} Studies of robots approaching and handing objects to people show that approach direction, distance and handover configuration shape people's preferences~\cite{dautenhahn2006how,walters2007robotic,koay2007exploratory,cakmak2011human}. Robots estimate where a person points from body parts tracked by depth cameras, along head-to-hand or shoulder-to-hand lines, which learned models and fitted corrections improve~\cite{nickel2007visual,droeschel2011learning,mayer2015modeling}. Robots learn gestures, handshakes and hugs from recorded two-person interactions~\cite{ko2021airact2act,prasad2025latent,huang2026beyond}, Panoptic recordings of three people train models that predict one person's nonverbal signals from the others~\cite{joo2019social}, robots are tested against people replayed or simulated~\cite{chao2022handoversim,christen2023handover,wang2024genh2r,biswas2022socnavbench,thumm2024hrgym}, Habitat 3.0 places humanoid avatars beside robots in simulated homes~\cite{puig2024habitat3}, and simulation matched to a real scene can track real-robot performance~\cite{xiao2026h2rbench,li2024simpler,jain2026polaris,kadian2020sim2real}. Language models also write robot programs~\cite{liang2023codeaspolicies} and rewards refined with feedback from simulation~\cite{ma2024eureka}. Where recorded pairs teach a robot one person's motion or signals from the other's and replayed partners come without the response a person gave them, our recordings hold both sides with the objects between them, so we score what an initiator's device-free 3D body shows against the response a person gave, and replay these people in a physics twin of their room, where they test the humanoid controllers a coding agent writes.

\section{Wearable-Free Human Real2Sim2Real}
\label{sec:method}

\begin{figure*}[t]
  \centering
  \includegraphics[width=\linewidth]{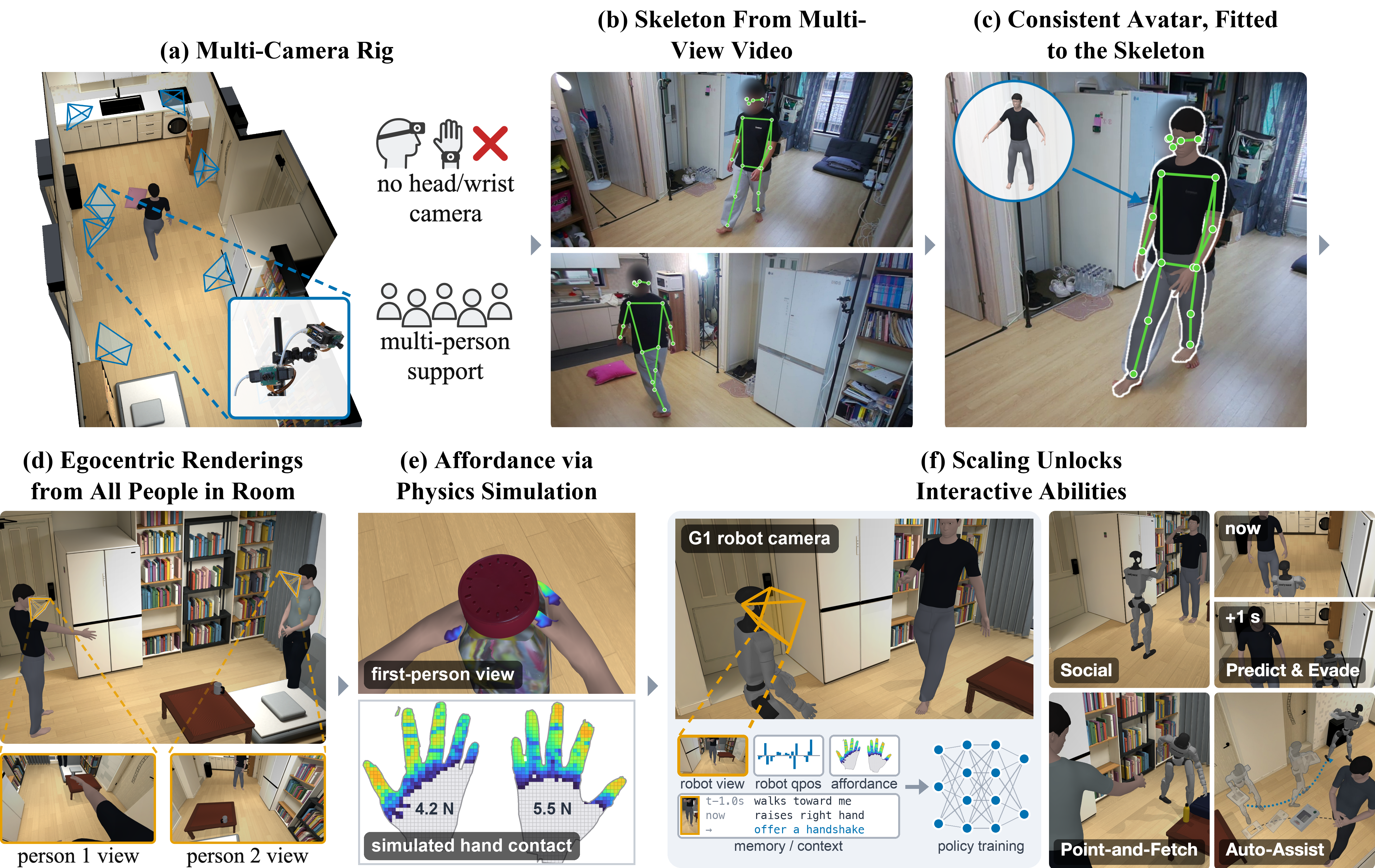}
  \caption{\textbf{Method overview.} (a) A multi-camera rig records everyone in the room without any gadgets. (b) 2D keypoints from every view are triangulated into each person's 3D skeleton. (c) A 3D avatar with shape and appearance fixed per person is fitted to it. (d) Each person's first-person view is rendered from their avatar's eyes in a digital twin aligned to the real cameras, and each view comes with the 3D body motion that produced it. (e) Simulated contact of both hands with a held jar, with each hand's force, beside the person's first-person view. (f) A simulated Unitree G1 in the twin with its camera view (left) and among recorded people in the four tasks of \cref{fig:teaser}a (right).}
  \label{fig:method}
\end{figure*}

From synchronized recordings in a calibrated room, we give a robot natural interaction data, every person present rendered from any viewpoint with the actions behind them, and recorded partners to train and test it against (\cref{fig:method}).

\subsection{Wearable-free capture}
\label{sec:capture}

We install a smaller version of the OmniRobotHome capture setup~\cite{lee2026omnirobothome}, which tracks people and objects in a home with 48 hardware-synchronized cameras, and what this paper adds begins after capture (\cref{sec:real2sim,sec:render,sec:partners}). Eight global-shutter cameras around the room record at 30 fps, hardware-synchronized and wired to one recording computer, so no one carries a device to fit, charge or offload, and people move and interact freely, alone or several at once, for as long as a session lasts. The cameras are calibrated with a ChArUco board~\cite{garrido2014aruco}, and instead of being fitted with a device, each person records one registration clip of about 25\,s, from which their avatar is sized.

\subsection{Human real-to-sim}
\label{sec:real2sim}

\paragraph{Room.} A digital twin of the room is modeled by hand and then refined by a GPT-6 Astra~\cite{openai2026gpt6astra} agentic system from the floor plan and photographs, and one rigid transform places the cameras, people and objects in it at metric scale.

\paragraph{People.} In each view, the public YOLOX-m~\cite{ge2021yolox} detector and RTMPose-m~\cite{jiang2023rtmpose} pose model, run as released, detect people and estimate 17 body keypoints, which are triangulated across views, tracked for each person and refined over a recording with temporal and bone-length constraints. Each avatar is a MakeHuman~\cite{bastioni2008ideas} body scaled to the person's bone lengths from the registration clip and posed frame by frame with inverse kinematics, with fixed clothing and hair so that a person looks the same from every view.

\paragraph{Objects and contact.} Handled objects are modeled at their measured sizes, and in the renders each rests until pickup, moves with the avatar's hand until release and then rests on its destination. Hands and objects are reconstructed independently: RTMW~\cite{jiang2024rtmw} estimates 21 keypoints per hand in every view, triangulated and fitted to a hand skeleton, and each object's 6D pose is fitted in every frame to its SAM~2~\cite{ravi2024sam2} masks in all views. Where the hand surface meets the object, a force solve finds contact forces within friction limits that supply the force and torque the object's motion needs, and \cref{sec:exp-twin} applies it to the reconstructed hands and objects (settings in the supplementary material).

\subsection{Demonstrations from any viewpoint}
\label{sec:render}

For each person $a$, the head frame $T^{W}_{H_a,t}$ is the pose of that person's avatar head, and the head-to-camera transform $T^{H_a}_{E_a}$ places a camera at the avatar's eye midpoint, so the view is head-directed rather than measured gaze. The camera pose and the rendered view are
\begin{equation}
  T^{W}_{E_a,t} = T^{W}_{H_a,t}\, T^{H_a}_{E_a}, \qquad
  \egovideo_{a,t} = R\big(S_t,\, T^{W}_{E_a,t},\, K_E\big),
  \label{eq:render}
\end{equation}
where $R$ is MuJoCo's renderer~\cite{todorov2012mujoco}, $S_t$ holds the twin, the other people's avatars and the handled objects at time $t$, and $K_E$ is a pinhole camera pitched down. Each person's own avatar is drawn except the inside of the head, so their hands and the objects they hold appear in their view. Replacing the eye camera in \cref{eq:render} with a camera at a robot's height or around the object the person handles renders the same moment from a viewpoint that no camera recorded, without the person's own avatar or any robot. Because $S_t$ is a simulation, it can also hold objects of other recordings, so one recording yields scenes that no camera recorded.

Because every person is reconstructed in 3D, each rendered view comes with what the person did, which serves as the action label a robot learns from. Pickup and put-down points are read from the 3D body motion by a fixed rule (supplementary material), and in interactions the label is the response the person gave, such as which object they brought or whether a dropped object was given back.

\subsection{Recorded people as partners}
\label{sec:partners}

In the twin, the robot plays the responder from where the responder stood while the initiator is replayed as recorded, as kinematic collision shapes fitted to their avatar that the robot and objects can touch but not move, so the robot responds to motion a person really made rather than a scripted one. The data reaches the robot in two ways. First, a policy trained only on the responders' rendered demonstrations maps a rendered view and the responder's own pose to the responder's action. Second, a coding agent built on Claude Opus 5.5~\cite{anthropic2026claudeopus55} writes the humanoid's controller as a program and tests it against the replayed initiators, repeating
\begin{equation}
  \pi_{k+1} = \mathcal{A}\big(g,\, \pi_k,\, C(\mathrm{Sim}(\pi_k, P))\big), \qquad k = 0, 1, \dots,
  \label{eq:agent}
\end{equation}
where $\mathcal{A}$ is the agent, $\pi_k$ the controller after $k$ rounds, $g$ the task, $P$ the replayed people, $\mathrm{Sim}$ the physics simulation of the twin and $C$ a fixed checker that scores each rollout through a sequence of gates (right box, lift, presentation to the person and no fall; checker and prompt in the supplementary material), within a budget of 400 simulated episodes per run. Every run starts from one example controller $\pi_0$, written to choose a box along the person's shoulder-to-wrist ray, walk to it, grasp it from above, carry it and present it, and no person edits the agent's controllers. Balance and walking come from NVIDIA's GR00T whole-body controller~\cite{nvidia2026gr00twbc} on a Unitree G1 humanoid~\cite{unitree2024g1} with two UMI grippers~\cite{chi2024umi,zakka2022menagerie}, and the controller commands walking velocity, arm joints and grasp. Instead of images, it reads the furniture map, drifting odometry, and the person's 3D keypoints and the boxes' poses only while a modeled head camera sees them, with a detector's rate, latency, noise and dropout (supplementary material).

\begin{figure*}[t]
  \centering
  \includegraphics[width=\linewidth]{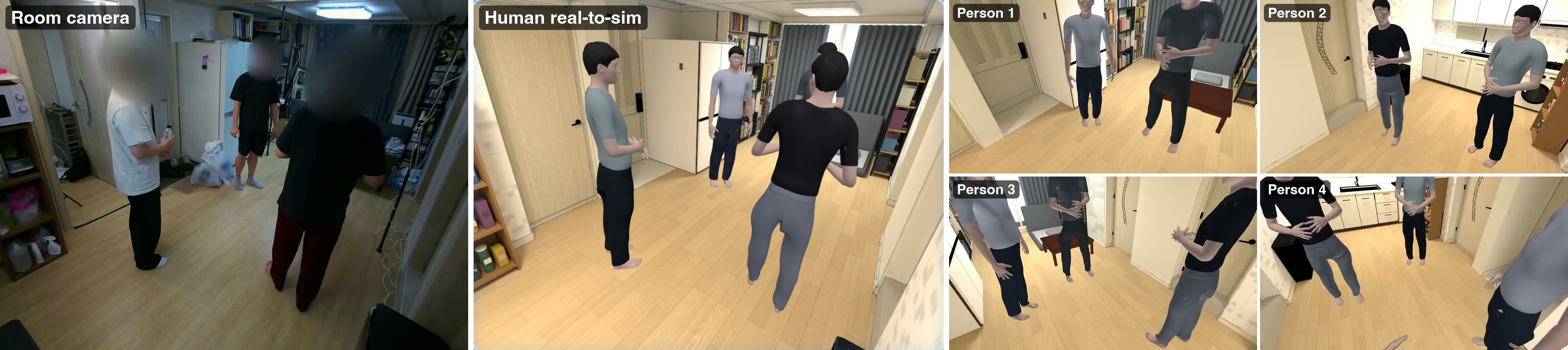}
  \caption{\textbf{Everyone present, each with a first-person view.} In a four-person conversation recorded without any gadgets, every person the cameras record gets a rendered first-person view of the same moment.}
  \label{fig:four}
\end{figure*}

\newsavebox{\socleftbox}
\begin{figure*}[t]
  \centering
  \sbox{\socleftbox}{\begin{minipage}[t]{0.700\linewidth}\vspace{0pt}\centering
  \includegraphics[width=\linewidth]{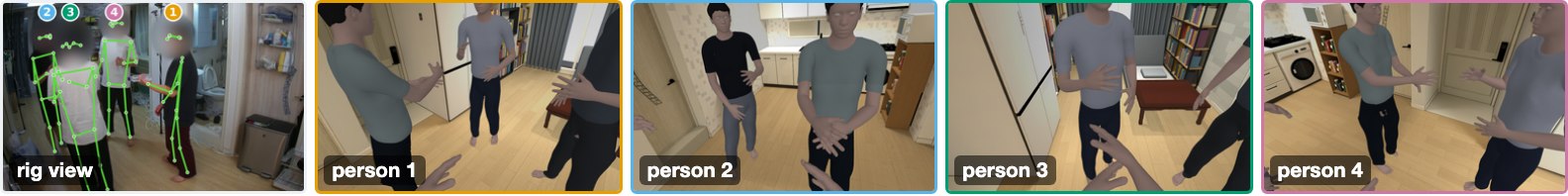}\par\vspace{2pt}
  {\fontsize{7}{8.4}\selectfont (a) Multi-person example: four-person conversation}\par\vspace{4pt}
  \includegraphics[width=\linewidth]{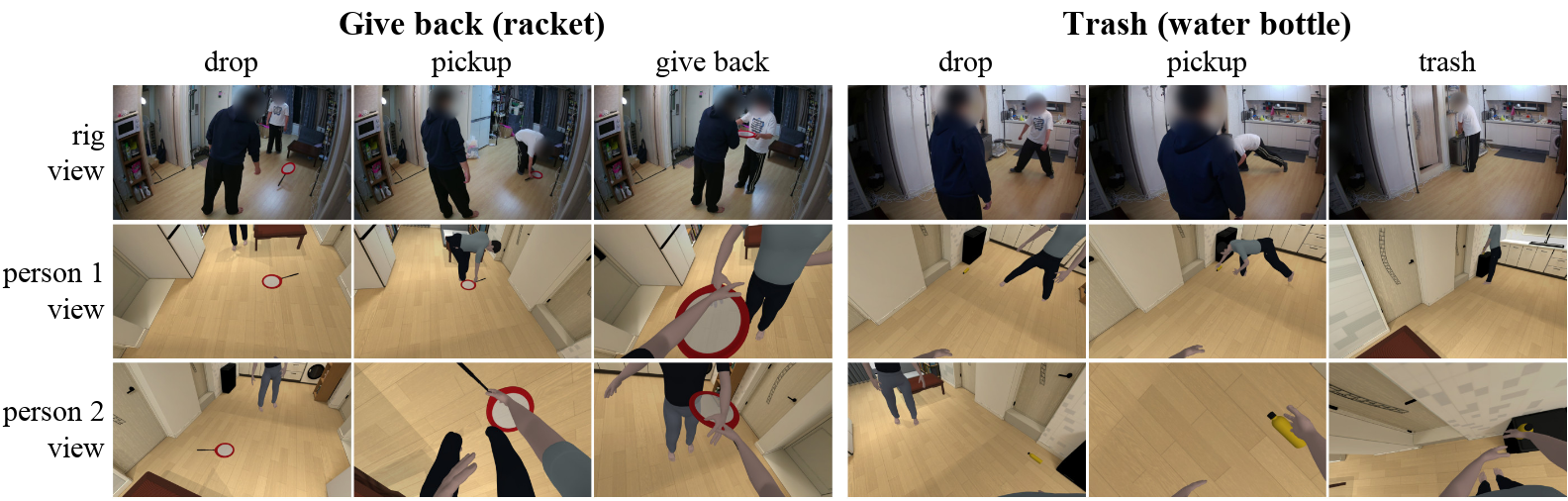}\par\vspace{2pt}
  {\fontsize{7}{8.4}\selectfont (b) Drop and decide from both participants}\par\vspace{5pt}
  \begin{minipage}[b]{0.8006\linewidth}\centering
    \includegraphics[width=\linewidth]{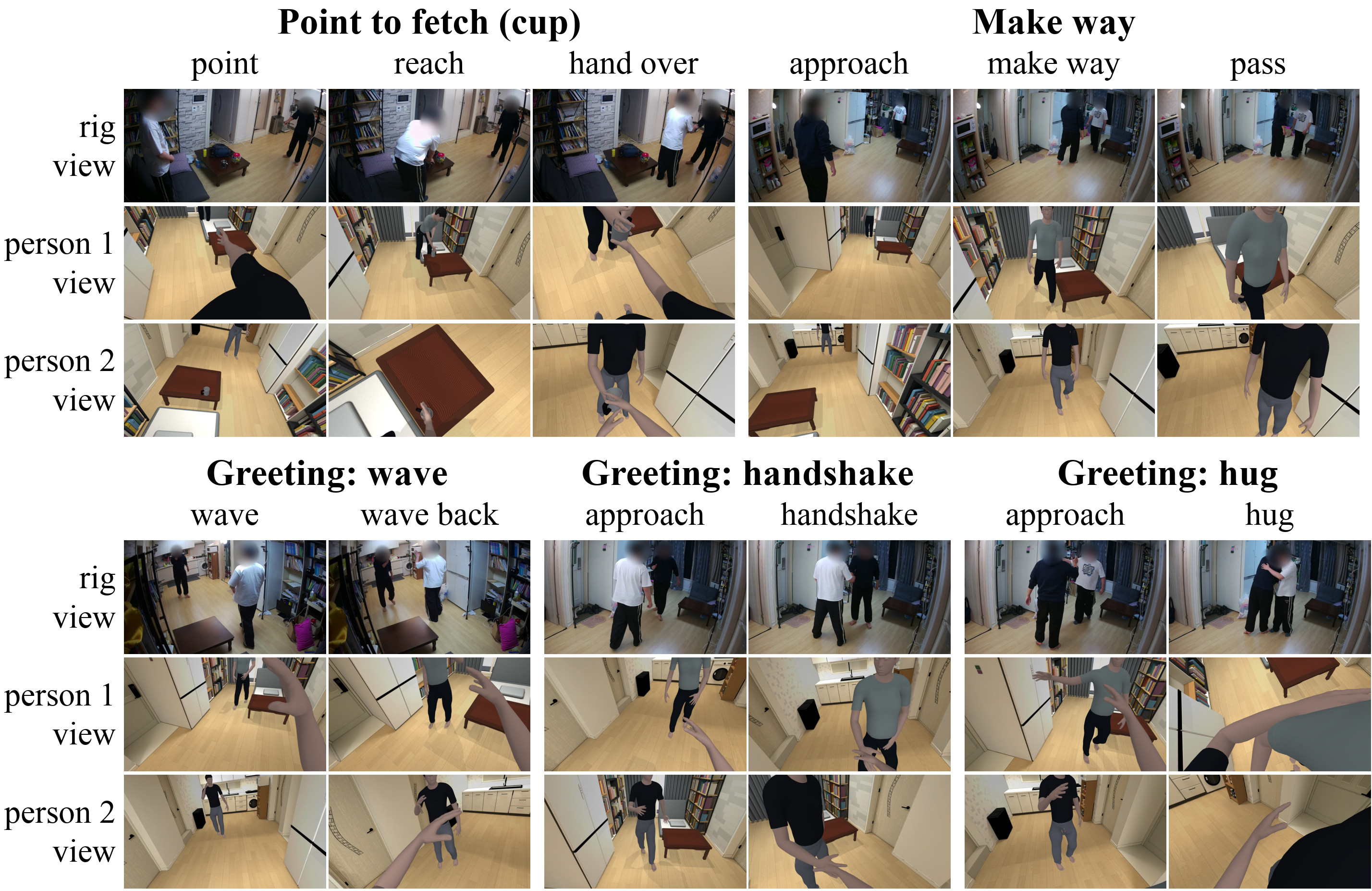}\par\vspace{2pt}
    {\fontsize{7}{8.4}\selectfont (e) More social interactions}
  \end{minipage}\hfill
  \begin{minipage}[b]{0.1893\linewidth}\centering
    \includegraphics[width=\linewidth]{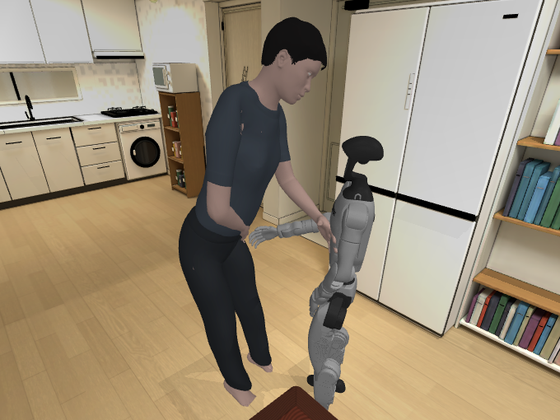}\par\vspace{2pt}
    {\fontsize{7}{8.4}\selectfont (f) Handshake}\par\vspace{2pt}
    \includegraphics[width=\linewidth]{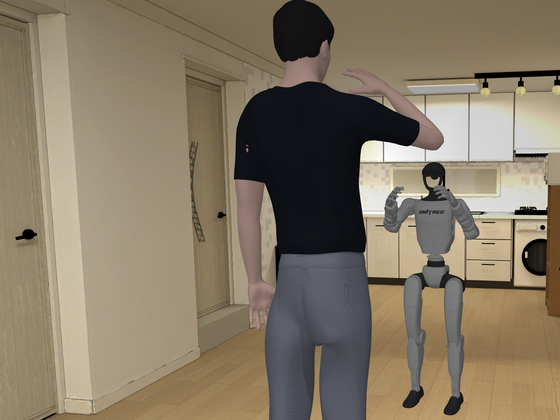}\par\vspace{2pt}
    {\fontsize{7}{8.4}\selectfont (g) Wave}\par\vspace{2pt}
    \includegraphics[width=\linewidth]{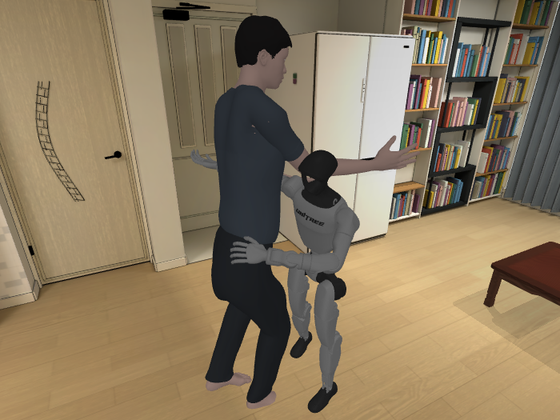}\par\vspace{2pt}
    {\fontsize{7}{8.4}\selectfont (h) Hug}
  \end{minipage}
  \end{minipage}}%
  \usebox{\socleftbox}\hfill
  \begin{minipage}[t][\dimexpr\ht\socleftbox+\dp\socleftbox\relax][s]{0.288\linewidth}\vspace{0pt}\centering
    \includegraphics[width=\linewidth]{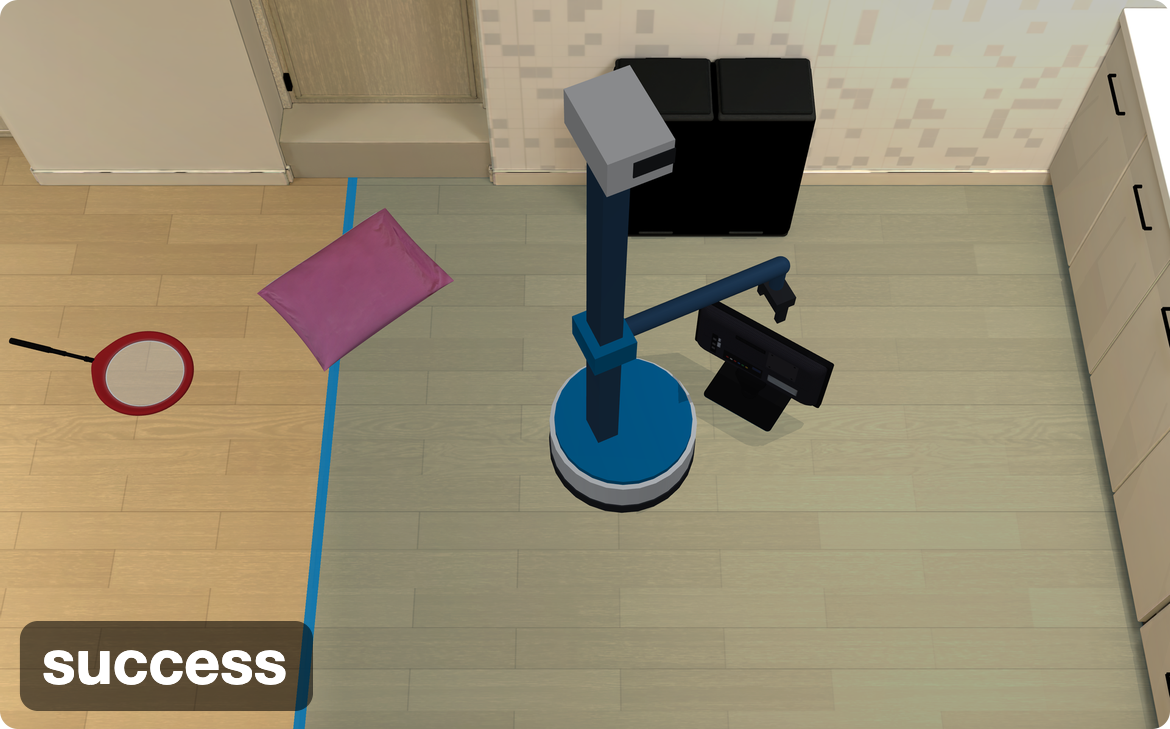}\par\vspace{2pt}
    \includegraphics[width=\linewidth]{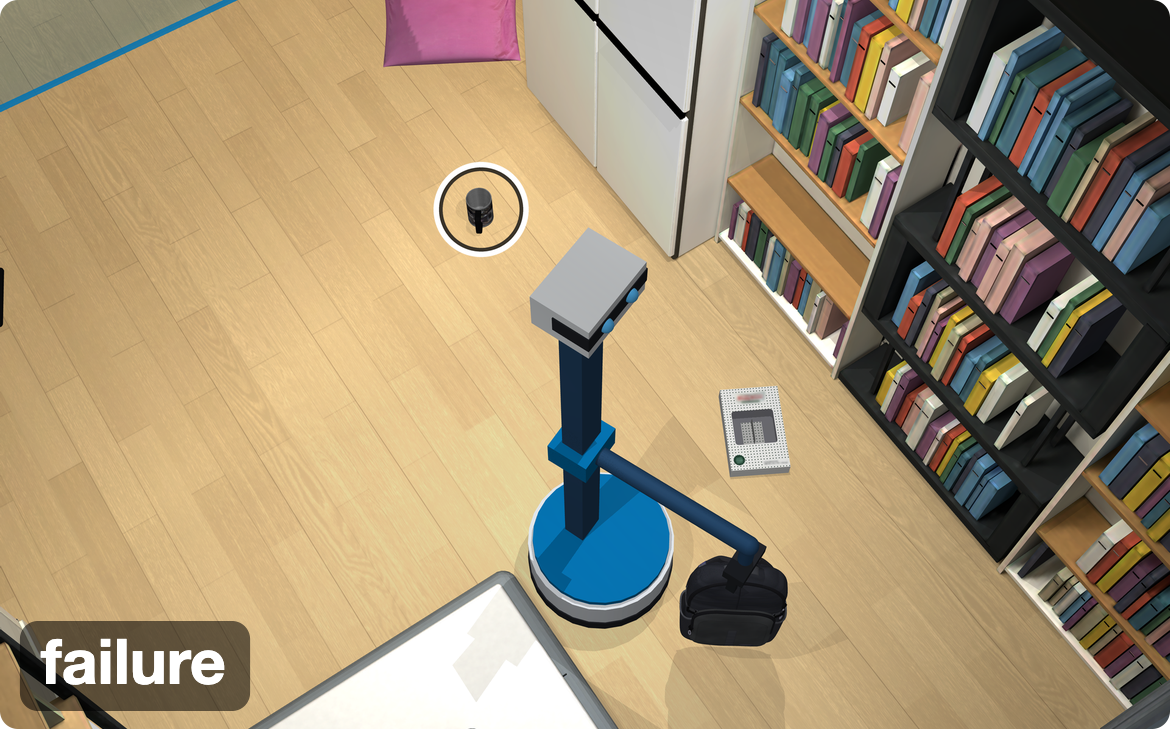}\par\vspace{2pt}
    {\fontsize{7}{8.4}\selectfont (c) Robot rollouts}\par\vfill
    \includegraphics[width=\linewidth]{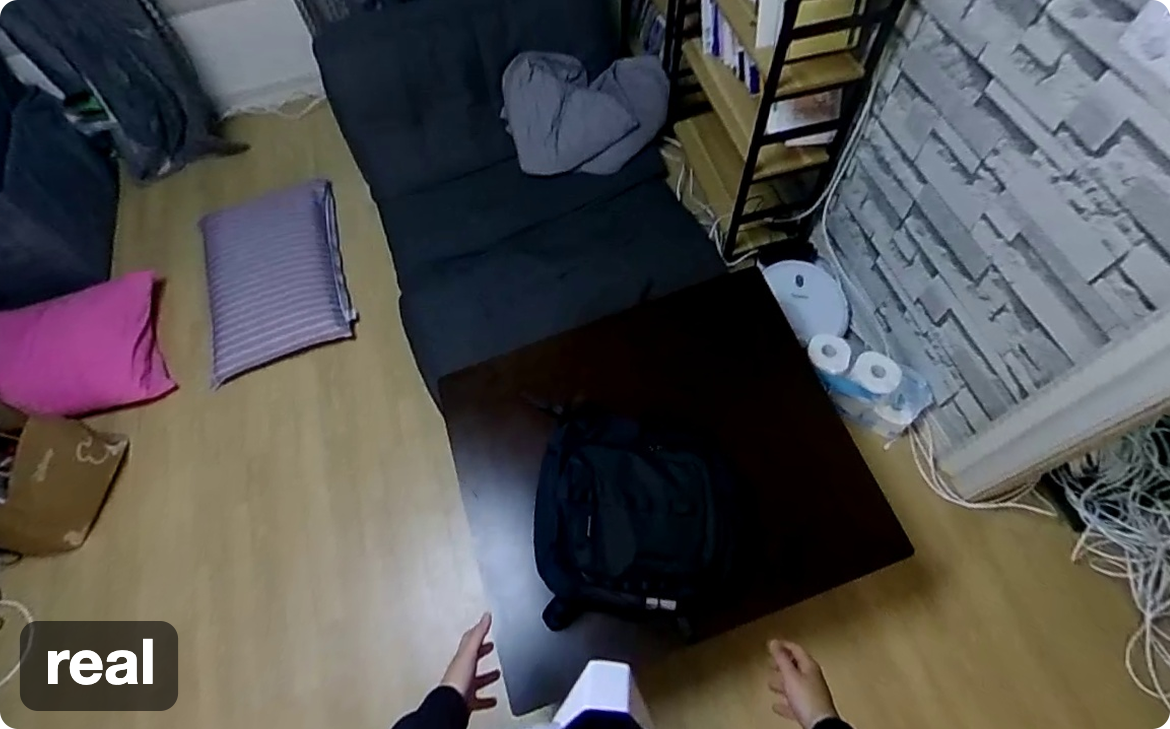}\par\vspace{2pt}
    \includegraphics[width=\linewidth]{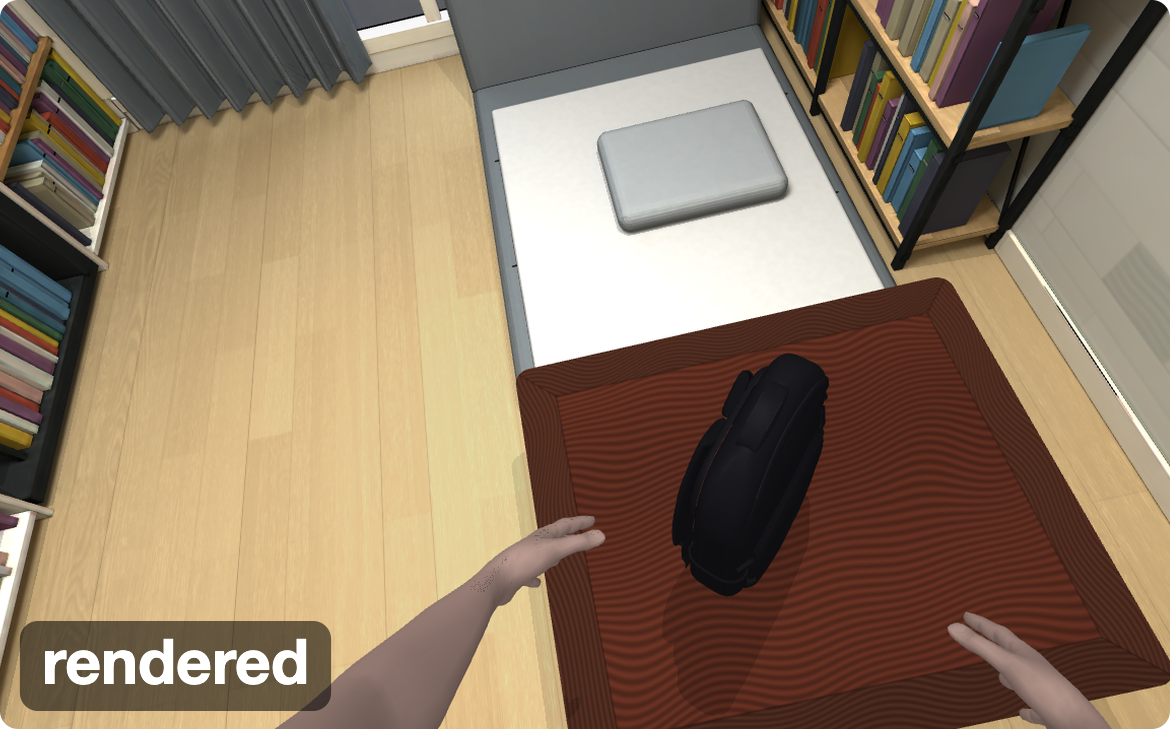}\par\vspace{2pt}
    {\fontsize{7}{8.4}\selectfont (d) Real and rendered}
  \end{minipage}
  \caption{\textbf{Multi-human and social results.} One capture yields every participant's rendered first-person view of the same interaction (a, b, e), and a kinematic Unitree G1 humanoid~\cite{unitree2024g1} plays recorded human greetings, retargeted to its joints, where the human responder stood (f to h). Panel (c) shows a successful and a failed choose-and-place rollout in the digital twin, and (d) a rendered first-person frame beside the frame of a head-worn 360 camera at the same instant, cut to the rendered camera's direction.}
  \label{fig:social}
\end{figure*}

\begin{figure*}[t]
  \centering
  \includegraphics[width=\linewidth]{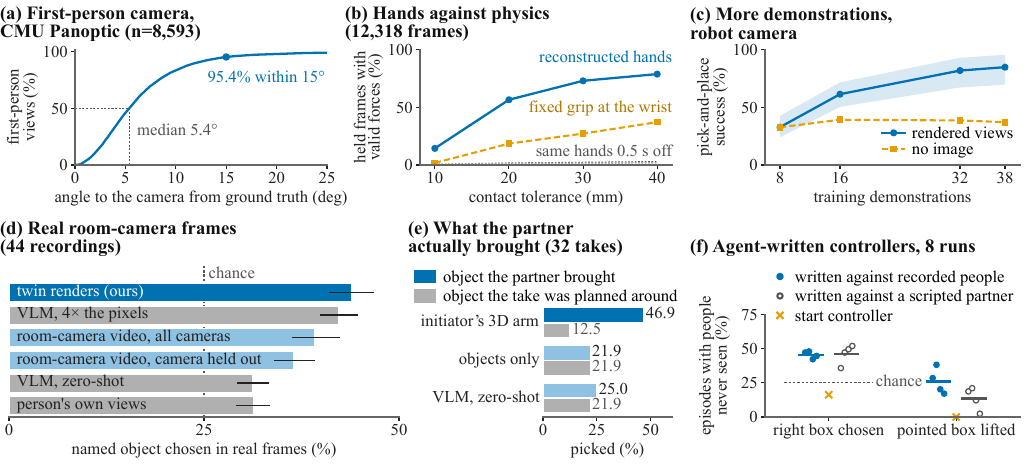}
  \caption{\textbf{What one wearable-free capture gives a robot.} (a) The first-person camera rebuilt from the room cameras points a median 5.4 degrees from the ground-truth one over 8,593 Panoptic views. (b) At every contact tolerance, the reconstructed hands explain the separately reconstructed object's motion in far more held frames than a fixed grip at the wrist or the same hands shifted by 0.5\,s. (c) Choose-and-place success in the twin from a robot camera, in frames where the named object covers at least 200 pixels, rises from 8 to 32 wearable-free demonstrations and holds at 38, while a no-image learner given the same camera pose and object positions stays flat. (d) On real room-camera frames, a learner trained only on twin renders beats the same learner trained on the room cameras' own video and a zero-shot vision-language model at the same resolution. (e) In the 32 point-to-fetch takes where the partner brought an unplanned object, the initiator's 3D arm picks the brought object in 15 and the planned one in 4. (f) Controllers that a coding agent wrote against recorded people (lift 26.0\%) or a scripted partner (13.6\%) choose the box that people they never met point at in 45.8\% of episodes (chance 25\%) and lift it in 19.8\%; the start controller does neither. Bands and bars: 95\% bootstrap intervals over test recordings.}
  \label{fig:quant}
\end{figure*}

\section{Experiments}
\label{sec:experiments}

Because our contribution is the data, we keep simple learners fixed and vary only the data (every protocol and interval in the supplementary material). To choose and place, a frozen DINOv2 encoder~\cite{oquab2023dinov2} with two small attention heads, trained on human data only, maps one 392$\times$224 image, the instruction, the camera's pose and the positions of the nine task objects to a choice among these objects and a put-down point, which a kinematic mobile robot in the twin carries out (\cref{fig:social}c), succeeding when the named object rests inside the instructed area. The recording supplies the named object at its pickup spot, and the other eight stand near pickup spots of other training recordings, so every scene places the named object among objects that its recording never held. We test from a robot camera 1.2\,m high at a random free spot around the target, with the person left out (supplementary material).

\subsection{Capture, data quality and cost}
\label{sec:exp-capture}

Each person needs one minute of preparation, against five with a head-worn 360 camera, and in one session the rig ran for 13.8 hours and recorded 13.7 of them with no dropped frames (consent and data in the supplement). We use 180 single-person pick-and-place recordings (0.49\,h) of three demonstrators, 84.4\% of them accepted, 357 two-person recordings (0.92\,h) of four tasks, 204 of them tested, and a 4.6-minute four-person conversation (\cref{fig:four,fig:social}a).

\subsection{Accuracy of the twin}
\label{sec:exp-twin}

For people, we run our capture pipeline on the five HD views of the four CMU Panoptic~\cite{joo2015panoptic} sequences of VoxelPose~\cite{tu2020voxelpose} and on Shelf~\cite{belagiannis2014shelf}, and score it with the official VoxelPose code. With no part trained on either benchmark and working offline over whole tracks, as when it builds the twin, it finds 99.7\% of the people in Panoptic (recall at 500\,mm) at 25.4\,mm mean per-joint position error (MPJPE), reaches 27.1\,mm on the joints and sequences on which the training-free online RPT~\cite{bermuth2025rpt} reports 30.6\,mm, and 96.8\% PCP on Shelf (supplementary material). By the eye-camera rule of \cref{eq:render}, the reconstructed first-person camera points a median 5.4 degrees from the ground-truth one, 95.4\% of views within 15 degrees (\cref{fig:quant}a).

The reconstructed hands agree with physics. Over 12,318 frames in which a hand holds a rigid object, in 113 pick-and-place recordings, the observed hands, sinking into the object at most twice their reconstruction error (median limit 27.4\,mm), supply within friction limits the force and torque that the separately reconstructed object motion needs in 70.1\% of frames (95\% CI 65.4 to 74.8), against 25.1\% for a fixed grip at the wrist and 1.7\% for the same hands shifted by 0.5\,s (\cref{fig:quant}b), so the reconstructed grasp explains the motion through both its shape and its timing.

\subsection{Rendered views that carry over to real frames}
\label{sec:exp-scaling}

More wearable-free demonstrations improve the learner, trained on the person's own views and on re-renders of its recordings from 1.6\,m around the object: on held-out recordings of the first demonstrator, success rises from 32.8\% with 8 demonstrations to 81.8\% with 32 and 84.7\% with 38 in frames where the named object covers at least 200 pixels, and from 23.7\% to 61.9\% and 62.7\% over every frame (\cref{fig:quant}c). On 55 recordings of two other demonstrators, in twin frames rendered at the room cameras' fixed poses, which hide where the target is, the learner with re-renders chooses the named one of nine in 51.8\% (95\% CI 44.2 to 59.4), against 33.8\% with the person's views alone and 17.1\% without an image (chance 11.1\%), so re-rendering one capture supplies the views the person never recorded.

In 1,152 real frames from four of the room cameras, taken before the pointing in 44 point-to-fetch recordings that train none of these learners, the learner with re-renders, never trained on a room camera's view, chooses the named object in 43.9\% (chance 25\%), against 31.3\% with the person's views alone or without an image and 31.2\% for the zero-shot vision-language model Qwen2.5-VL-7B~\cite{bai2025qwen25vl}, which needs four times the pixels to match it (42.2\%, \cref{fig:quant}d). The same learner trained on the room cameras' own video of its 38 training recordings reaches 39.2\% with the test camera among its training cameras and 36.5\% with it held out (4.7 and 7.4 points lower, 95\% CIs 1.5 to 7.8 and 4.2 to 10.3). We attribute the gap to the scenes the twin composes and renders around the object.

\subsection{Both sides of an interaction}
\label{sec:exp-social}

One recording supplies both sides of each interaction, which no wearable records, so what the initiator did is scored against the response a person actually gave. Of our four two-person tasks (\cref{fig:social}b, e), we report the two whose response acts on an object (\textit{greeting} and \textit{make way} in the supplementary material): in \textit{point to fetch} the initiator points at one of four objects on a table and the responder brings the one they read from it, scored as right, and in \textit{drop and decide} the responder decides alone whether to give back or throw away the object the initiator dropped. Every rule is chosen on three of our four two-person teams, in which each person initiates and responds once, and tested on the fourth, as is every baseline and learner for these two tasks (supplementary material).

\begin{figure}[t]
  \centering
  \includegraphics[width=\linewidth]{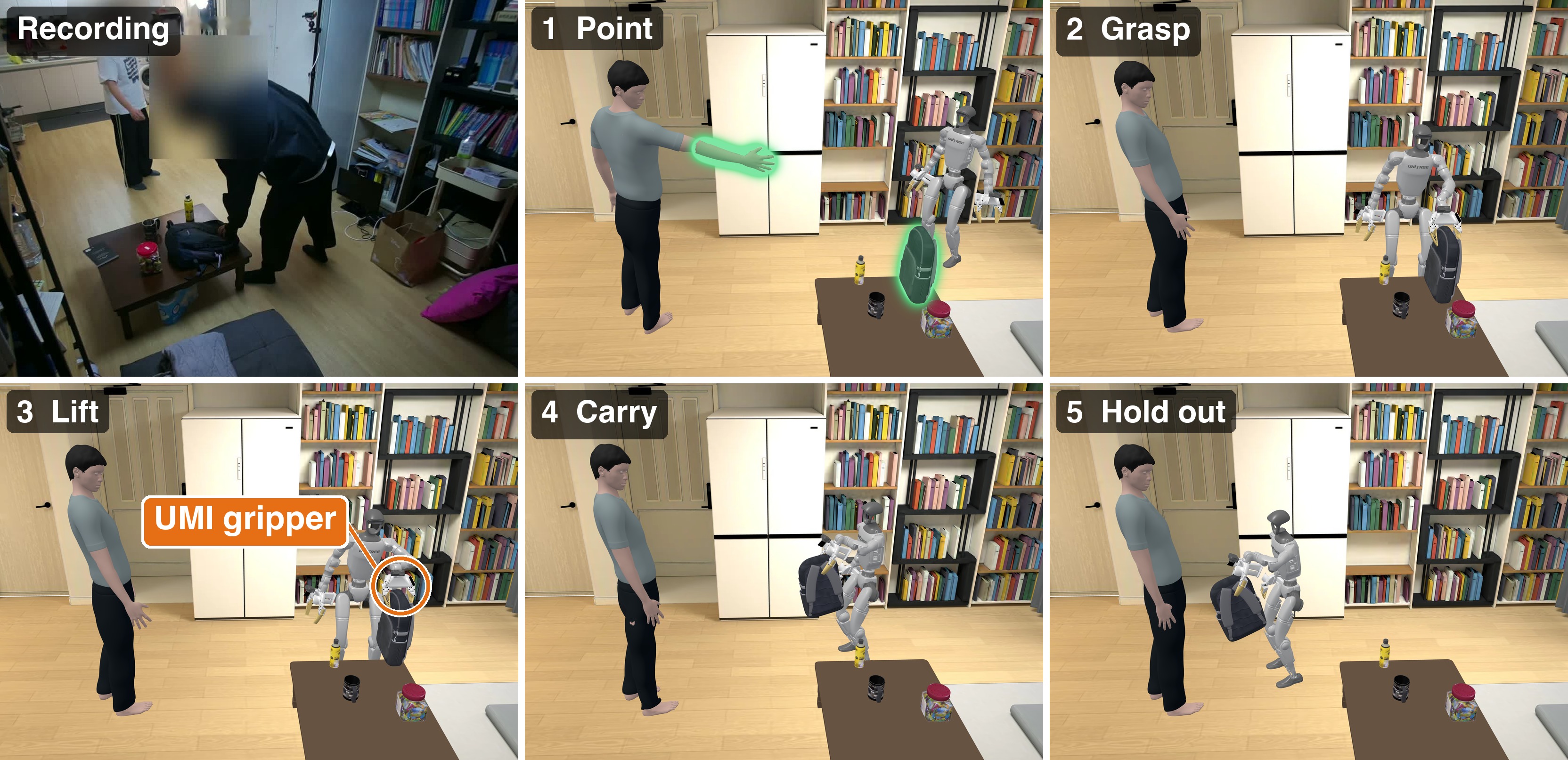}\par
  \vspace{0.5pt}
  \includegraphics[width=\linewidth]{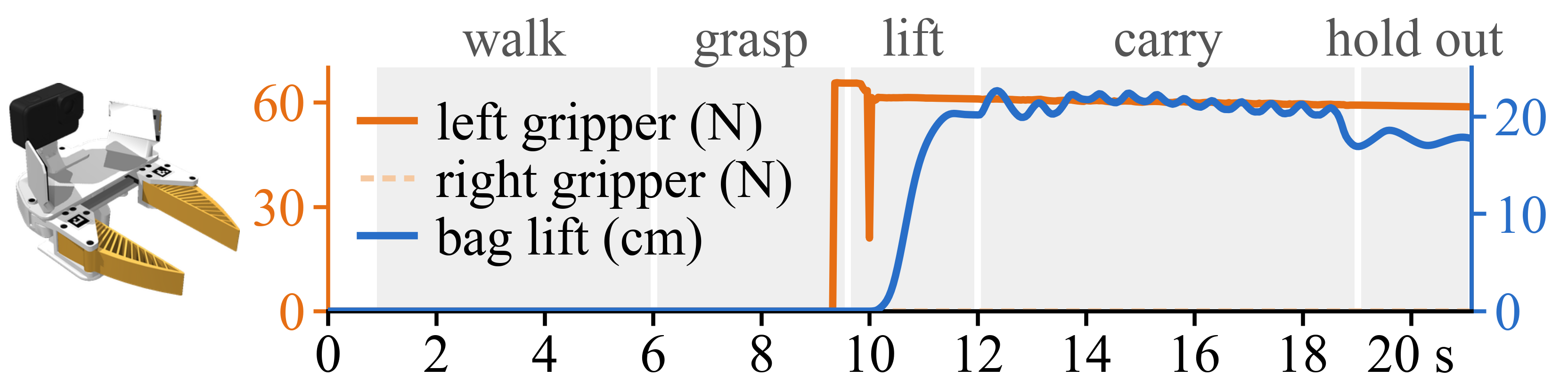}
  \caption{\textbf{A simulated humanoid among recorded people.} In the twin of a recorded fetch scene (top left, faces blurred), a Unitree G1 humanoid~\cite{unitree2024g1} with two UMI grippers~\cite{chi2024umi,zakka2022menagerie}, run by a scripted controller, reads the replayed person's pointing (green) from their exact 3D keypoints, without the detector noise of \cref{sec:partners}, while they are in view of a modeled head camera, takes all other poses from the simulator, and fetches the backpack in one continuous MuJoCo~\cite{todorov2012mujoco} episode; the strip shows each gripper's load and the backpack's lift.}
  \label{fig:partner}
\end{figure}

In \textit{point to fetch}, where only the initiator tells the objects apart, the initiator's shoulder-to-wrist line, a classic pointing cue~\cite{nickel2007visual,droeschel2011learning,mayer2015modeling}, reconstructed in 3D without any device and chosen as a fixed rule on the training teams, picks the object that the responder brought in 57.7\% of recordings, against 32.7\% for the objects alone and for a vision-language model reading the robot's views, a gain of 25.0 points (95\% CI 7.7 to 40.4), while a learner that sees the same people only as pixels in the robot's rendered views stays at chance (24.6\% against 25\%), so the pointing is read from the 3D body, not from pixels. A follow-up analysis uses the plan of the takes, shot in blocks around one object: in the 32 of the 52 recordings in which the responder brought another object, the initiator's arm picks the brought object in 46.9\% and the planned one in 12.5\% (15 against 4, exact sign test $p = 0.019$), against 21.9\% for the objects alone (\cref{fig:quant}e), so the arm shows what the partner brought. In \textit{drop and decide}, the responder's 3D wrists give the decision read from video in 95 of the 98 test recordings, and a policy that must read the object from the responders' rendered views rises from 58\% to 79\% as its training recordings grow fourfold, while with the image blanked it stays at 54 to 56\% (supplementary material).

\subsection{Partners in the twin and a physical G1}
\label{sec:exp-sim}

In point to fetch, four identical boxes replace the four objects, and the right one is the box the partner brought. The coding agent of \cref{eq:agent} rewrites $\pi_0$ in eight independent runs, four against the 11 recordings of one person and four against a scripted pointing partner with that person's body, and each controller is tested three times on each of the 41 recordings of three people it never met. The eight controllers together choose the right box in 45.8\% of episodes (95\% CI 36.0 to 56.0), against 25\% chance, while $\pi_0$, which casts a shoulder-to-wrist ray at the boxes but waits for a hand-set pointing test, names no box in 49 of the same episodes, is at chance in the rest (16.3\% in all) and lifts no box, against 19.8\% lifted and 4.2\% fetched for the eight (\cref{fig:quant}f). Both sets choose equally often (45.5 and 46.1\%), but those written against recorded people lift the right box in 26.0\% of episodes against 13.6\% for the scripted partner (95\% CI of the gain 0.2 to 25.6): recorded people make better partners. \Cref{fig:partner} shows a backpack fetch.

\paragraph{A physical humanoid.}\label{sec:exp-real} On a physical Unitree G1 EDU humanoid in a building and setup that no recording saw, the same policy as in the twin (\cref{fig:teaser}b) reads a live person from the robot's head camera, greets back with the hand raised above the shoulder and moving in 5 of 5 trials, and picks up the big box the person points at among three in 2 of 5 (\cref{fig:teaser}c).

\section{Discussion}
\label{sec:discussion}

Room cameras without any gadgets supply the data interactive physical intelligence is missing and devices cannot: natural interaction with both sides recorded, every viewpoint rendered with its actions, and people replayed as partners. Removing the wearable shifts the cost of such data from devices to recording more people for longer.

\paragraph{Limitations and future work.} Our robot evaluation runs in one room with five people who knew the hypotheses, against replayed people who do not react, and the physical humanoid ran ten trials in one building; many homes, more people, unscripted interactions and reactive avatars~\cite{zhang2025primal} would test how far these trends hold. Next come manipulation learned from the reconstructed contact forces and agent-written controllers that fetch as reliably as they choose.

{
    \small
    \bibliographystyle{ieeenat_fullname}
    \bibliography{main}
}

\clearpage
\maketitlesupplementary
\appendix

\section{Ethics}
\label{sec:supp-ethics}

All recorded people are the authors themselves, adults who knew they were being recorded and gave written consent to the use of their recordings for research and to publication of images in which their faces are identifiable. Because everyone recorded is one of the consenting authors, the recordings were not submitted for IRB review.

\section{Comparison with related data and methods}
\label{sec:supp-positioning}

\Cref{tab:supp-positioning} places our recordings beside the closest datasets and methods. Our rig is a smaller version of OmniRobotHome~\cite{lee2026omnirobothome}, which delivers live human and object states to robot controllers; we add the physics twin, which turns each recording into first-person and robot-view demonstrations with the actions behind them, sets the objects of other recordings around each person and replays the people as partners for a humanoid. Beyond Mimicry~\cite{huang2026beyond} learns whole-body human-humanoid interaction from human-human motion; our recordings also hold the objects between the two people, so a responder is scored against the object or decision that a person actually gave.

\begin{table*}[t]
  \centering
  \caption{\textbf{Recorded data and methods for interactive robots.} People, hours and objects as each work states them (ours: the longest session), and check marks for what it records or tests: both sides of an interaction (initiator and responder), first-person views of each person (recorded or rendered), recorded people replayed in a physics simulation, and a robot policy or controller tested in simulation or on hardware. Entries come from each work's abstract, and for Panoptic from its dataset page; a blank cell is not stated there. $^\dagger$Real and virtual object shapes. $^\ddagger$Real recordings, beside 119 hours rendered from motion capture.}
  \label{tab:supp-positioning}
  \small
  \setlength{\tabcolsep}{5pt}
  \begin{tabular}{@{}lccccccc@{}}
  \toprule
  Work & People & Hours & Objects & Both sides & First-person views & People in a physics twin & Robot tested \\
  \midrule
  Panoptic Studio~\cite{joo2015panoptic} & & 5.5 & & \checkmark & & & \\
  AIR-Act2Act~\cite{ko2021airact2act} & 102 & & & \checkmark & & & \\
  HOH~\cite{wiederhold2023hoh} & 40 & & 136 & \checkmark & & & \\
  InterHuman~\cite{liang2024intergen} & & & & \checkmark & & & \\
  CORE4D~\cite{liu2024core4d} & & & 3K$^\dagger$ & \checkmark & & & \\
  Harmony4D~\cite{khirodkar2024harmony4d} & 24 & & & \checkmark & & & \\
  EgoSim~\cite{hollidt2024egosim} & 13 & 5$^\ddagger$ & & & \checkmark & & \\
  OmniRobotHome~\cite{lee2026omnirobothome} & & & & & & & \checkmark \\
  HandoverSim~\cite{chao2022handoversim} & & & & & & \checkmark & \checkmark \\
  GenH2R~\cite{wang2024genh2r} & & & & & & & \checkmark \\
  Beyond Mimicry~\cite{huang2026beyond} & & & & \checkmark & & & \checkmark \\
  MimicGen~\cite{mandlekar2023mimicgen} & & & & & & & \checkmark \\
  Real2Render2Real~\cite{yu2025r2r2r} & & & & & & & \checkmark \\
  ACDC~\cite{dai2025acdc} & & & & & & & \checkmark \\
  DreMa~\cite{barcellona2025drema} & & & & & & & \checkmark \\
  \midrule
  Ours & 5 & 13.8 & 9 & \checkmark & \checkmark & \checkmark & \checkmark \\
  \bottomrule
  \end{tabular}
\end{table*}

\section{Result tables}
\label{sec:supp-tables}

This section gives the protocols of every experiment and the full results behind \cref*{fig:quant}, with 95\% confidence intervals. Unless a caption says otherwise, every interval is a 95\% bootstrap interval with the test recording as the resampling unit (10,000 resamples), after each recording's frames, queries, seeds and trials are averaged, and the means over agent runs resample runs and then recordings.

\begin{table*}[h]
  \centering
  \caption{\textbf{Protocols.} What each experiment trains on, tests on, scores and compares against. Counts are recordings, and no test recording is used for training or for choosing any model or setting.}
  \label{tab:protocols}
  \footnotesize
  \setlength{\tabcolsep}{3pt}
  \begin{tabular}{@{}p{0.14\linewidth}p{0.18\linewidth}p{0.23\linewidth}p{0.19\linewidth}p{0.19\linewidth}@{}}
  \toprule
  \raggedright Experiment & \raggedright Training data & \raggedright Test data & \raggedright Score & \raggedright Compared with \tabularnewline
  \midrule
  \raggedright People (\cref{tab:twin}) & \raggedright none from the benchmarks & \raggedright CMU Panoptic (4 sequences, 5 HD views) and Shelf & \raggedright joint error, recall, AP, PCP & \raggedright published methods \tabularnewline
  \raggedright Hands and objects (\cref*{sec:exp-twin}) & \raggedright none & \raggedright 12,318 held frames of 113 pick-and-place recordings & \raggedright frames whose contact explains the object's motion & \raggedright fixed grip; hands shifted by 0.5\,s \tabularnewline
  \raggedright Choose and place, twin (\cref*{fig:quant} and \cref{tab:real}) & \raggedright renders of 8 to 38 recordings of one demonstrator & \raggedright 15 of their held-out recordings; 57 recordings of two other demonstrators & \raggedright simulated success & \raggedright learner without an image; person's views alone \tabularnewline
  \raggedright Choose and place, real (\cref{tab:real}) & \raggedright the same renders & \raggedright 1,152 room-camera frames of 44 point-to-fetch recordings & \raggedright named object among four (chance 25\%) & \raggedright room cameras' own video; zero-shot VLM; person's views \tabularnewline
  \raggedright Two-person tasks (\cref{tab:social}) & \raggedright renders of three of the four teams & \raggedright the fourth team in turn: 52 point to fetch, 98 drop and decide & \raggedright the response the recorded responder gave & \raggedright chance; objects only; zero-shot VLM \tabularnewline
  \raggedright Agent-written controllers (\cref*{sec:exp-sim}) & \raggedright 11 recordings of one person, or a scripted partner & \raggedright 41 recordings of three other people, three trials each & \raggedright right box, lift, full fetch & \raggedright chance; example controller $\pi_0$ \tabularnewline
  \bottomrule
  \end{tabular}
\end{table*}

\begin{table}[h]
  \centering
  \caption{\textbf{People in the twin on public benchmarks.} Mean per-joint position error (MPJPE), recall at 500\,mm and average precision (AP) at 25 to 150\,mm on CMU Panoptic~\cite{joo2015panoptic} (VoxelPose protocol) and the percentage of correct parts (PCP) on Shelf~\cite{belagiannis2014shelf}, ours scored with the official VoxelPose code after filling joints marked as lost along each person's track. Lower rows: RPT's 13 joints and three sequences, with our frames every 12th as in VoxelPose. Other numbers are from each paper (VoxelPose's recall from MvP), and blank cells are not reported.}
  \label{tab:twin}
  \small
  \setlength{\tabcolsep}{2.5pt}
  \fitwidth{%
  \begin{tabular}{@{}lcccccccc@{}}
  \toprule
   & Trained on & MPJPE & Recall & \multicolumn{4}{c}{AP (\%) $\uparrow$} & Shelf \\
  \cmidrule(lr){5-8}
  Method & Panoptic & (mm) $\downarrow$ & (\%) $\uparrow$ & 25 & 50 & 100 & 150 & PCP (\%) $\uparrow$ \\
  \midrule
  VoxelPose~\cite{tu2020voxelpose} & yes & 17.68 & 98.1 & 83.6 & \textbf{98.3} & \textbf{99.8} & \textbf{99.9} & 97.0 \\
  MvP~\cite{wang2021mvp} & yes & \textbf{15.8} & 98.2 & \textbf{92.3} & 96.6 & 97.5 & 97.7 & \textbf{97.4} \\
  Dong \etal~\cite{dong2019mvpose} & no &  &  &  &  &  &  & 96.9 \\
  Ours & no & 25.4 & \textbf{99.7} & 46.6 & 93.6 & 99.0 & 99.3 & 96.8 \\
  \midrule
  RPT~\cite{bermuth2025rpt}, 13 joints & no & 30.6 & \textbf{99.8} &  &  &  &  &  \\
  Ours, 13 joints & no & \textbf{27.1} & 99.6 & 36.2 & 90.3 & 98.6 & 99.0 &  \\
  \bottomrule
  \end{tabular}%
  }
\end{table}

\begin{table}[h]
  \centering
  \caption{\textbf{Learners trained on renders, in the twin and in real frames.} Twin: simulated choose-and-place success (\%) on two demonstrators held out from training, from the person's viewpoint (a) and a 1.2\,m robot camera around the object (c), in one test run fixed in advance. Real: choice (\%) of the named object among four real objects on one table in real room-camera frames of 44 point-to-fetch recordings, mean [95\% CI]. `Room cameras' real video' is the same learner trained on the room cameras' real frames of the same recordings, the VLM is Qwen2.5-VL-7B~\cite{bai2025qwen25vl} locating each object by name, and the real-frame learner without an image is refitted at the room cameras.}
  \label{tab:real}
  \small
  \setlength{\tabcolsep}{3pt}
  \fitwidth{%
  \begin{tabular}{@{}lccc@{}}
  \toprule
   & \multicolumn{2}{c}{Twin success $\uparrow$} & Real, \\
  \cmidrule(lr){2-3}
  Learner & (a) person & (c) robot & fetch table $\uparrow$ \\
  \midrule
  Chance &  &  & 25.0 \\
  No image & 48.4 & 45.8 & 31.3 [28.3, 34.3] \\
  VLM, zero-shot &  &  & 31.2 [29.3, 33.2] \\
  \quad at 4$\times$ the pixels &  &  & 42.2 [40.0, 44.6] \\
  Room cameras' real video &  &  & 39.2 [36.3, 42.3] \\
  \quad test camera held out &  &  & 36.5 [34.1, 39.1] \\
  Person's views & 65.2 & 35.6 & 31.3 [29.2, 33.4] \\
  \quad + re-renders around the object & \textbf{71.6} & \textbf{76.2} & \textbf{43.9} [41.1, 46.7] \\
  \bottomrule
  \end{tabular}%
  }
\end{table}

\begin{table}[h]
  \centering
  \caption{\textbf{Both sides of an interaction, with the robot as the responder.} Right object in \textit{point to fetch} (the one the recorded responder brought) and right decision in \textit{drop and decide} (\%, mean over test recordings [95\% CI]). `Objects only' gives the response most often recorded for the objects on the training teams, the vision-language model (VLM) Qwen2.5-VL-7B~\cite{bai2025qwen25vl} answers one fixed question per task that lists the allowed answers, zero-shot, from the three robot-view frames the policy sees, the policy learns from the responders' rendered views, also with the initiator erased, and the initiator's 3D arm gives a shoulder-to-wrist ray or a rotation of it learned from the responders' choices.}
  \label{tab:social}
  \small
  \setlength{\tabcolsep}{4pt}
  \fitwidth{%
  \begin{tabular}{@{}lcc@{}}
  \toprule
  Responder & \twoline{Point to fetch}{(52) $\uparrow$} & \twoline{Drop and decide}{(98) $\uparrow$} \\
  \midrule
  Chance & 25 & 50 \\
  Objects only & 32.7 [21.2, 46.2] & 100 \\
  VLM, zero-shot & 32.7 [21.1, 46.1] & 50.0 [39.8, 60.2] \\
  Policy, robot view & 24.6 [15.0, 35.0] & 78.9 [73.7, 84.0] \\
  \quad initiator erased & 29.2 [19.2, 40.0] & 79.2 [73.8, 84.3] \\
  Initiator's 3D arm, fixed ray & \textbf{57.7} [44.2, 71.2] & n/a \\
  Initiator's 3D arm, learned ray & 47.3 [36.2, 58.5] & n/a \\
  \bottomrule
  \end{tabular}%
  }
\end{table}

\section{Data}
\label{sec:supp-data}

All recordings come from one furnished room and from five people, the authors, recorded between 23 September and 6 October 2026, and in one continuous session the rig ran for 13.80 hours and recorded 13.67 hours in total, with no dropped frames within the recordings. \Cref{tab:capture} compares the capture system with a head-worn 360 camera (a demonstration is accepted when its pickup and put-down are both detected and pass our quality checks), and \cref{tab:supp-data} lists every set the experiments use. For the first demonstrator, 80 recordings pass the label rule and 64 have an input frame, split into 44 training and 20 test recordings, of which up to 38 and 15 keep frames in which the named object covers at least 200 pixels. For the other two demonstrators, 57 of their 65 usable recordings have an input frame, since in 5 the pickup comes less than 1\,s after the start and in 3 no input frame has a valid head pose. The contact check uses the 113 of the 116 accepted recordings of the seven rigid objects that have a held frame. The real-frame test uses the 44 point-to-fetch recordings with frames before the pointing, since 8 begin pointing at their first frame, and \cref*{sec:exp-sim} writes controllers against 11 of the 52 point-to-fetch recordings, all of one person, and tests them on the 41 of three others. The pickup and put-down rule detects each bend of the body toward a surface and takes the lowest point of the grasping wrist dropped onto the twin's surface beneath it. The drop-and-decide decision is read from the raw video, and the rule that a responder wrist meets the initiator's wrist after the pickup bend (give back) or reaches the bin (throw away) gives the same decision in all 95 of the 98 test recordings in which it decides. A two-person recording is tested when its task's labels find the whole interaction in it; the recordings left out are mostly clips that end before the pickup (drop and decide), recordings with no pointing found or no frame before the responder moves (point to fetch), clips cut short at capture and role reversals (make way), and unclear gestures or responses that begin before the initiator's gesture (greeting).

\begin{table}[h]
  \centering
  \caption{\textbf{Capture system, data quality and actor burden.} The eight-camera rig of \cref*{sec:capture}, a smaller version of the OmniRobotHome setup~\cite{lee2026omnirobothome}, beside a head-worn 360 camera (RICOH THETA Z1). Data-quality rows cover 180 pick-and-place recordings of three demonstrators; the burden rows come from the session record, the head-worn camera's operator report and its specified maximum clip length.}
  \label{tab:capture}
  \small
  \setlength{\tabcolsep}{4pt}
  \fitwidth{%
  \begin{tabular}{@{}lcc@{}}
  \toprule
  Quantity & Ours (rig) & Head-worn 360 \\
  \midrule
  Cameras & 8 at 30 fps & 1 \\
  Frame sync, p50 / p99 (\textmu s) & 70.4 / 100.4 & n/a \\
  Reprojection error, held-out board views (px) & 1.63 & n/a \\
  \midrule
  Accepted demonstrations (\%) & 84.4 & n/a \\
  Accepted demonstrations per session hour & 128 & n/a \\
  Floor area with valid head pose (m\textsuperscript{2}) & 13.5 & n/a \\
  \midrule
  Preparation per person (min) & 1 & 5 \\
  Longest uninterrupted recording (min) & 60 & 25 \\
  Longest continuous session (h) & 13.8 & n/a \\
  People recorded at once & 4 & 1 \\
  \bottomrule
  \end{tabular}%
  }
\end{table}

\begin{table*}[t]
  \centering
  \caption{\textbf{Data used in each experiment.} Counts are recordings.}
  \label{tab:supp-data}
  \small
  \setlength{\tabcolsep}{3pt}
  \fitwidth{%
  \begin{tabular}{@{}lllll@{}}
  \toprule
  Set & People & Recorded & Used & Where \\
  \midrule
  Pick and place & 3 & 180 (0.49\,h) & 152 accepted & \cref{tab:capture} \\
  \quad first demonstrator & 1 & 87 & 8 to 38 training, 15 test & \cref*{fig:quant} \\
  \quad other two demonstrators & 2 & 93 & 57 & \cref{tab:real}, twin \\
  \quad seven rigid objects & 3 & & 113 & \cref*{sec:exp-twin} \\
  Point to fetch & 4 (4 teams) & 78 (13.4\,min) & 52; 44 real; 11 and 41 & \cref{tab:real,tab:social}, \cref*{sec:exp-sim} \\
  Drop and decide & 4 (4 teams) & 150 (23.2\,min) & 98 & \cref{tab:social} \\
  Greeting & 4 (3 teams) & 56 (10.4\,min) & 21 & \cref{tab:supp-social} \\
  Make way & 4 (3 teams) & 73 (8.4\,min) & 33, and 7 for training & \cref{tab:supp-social} \\
  Second two-person session & 4 & 49 & added training data & \cref{tab:social} \\
  Four-person conversation & 4 & 1 (4.6\,min) & & \cref*{fig:four} \\
  Longest recording & 1 & 1 (60\,min) & synchronization & \cref{tab:capture} \\
  \bottomrule
  \end{tabular}%
  }
\end{table*}

\section{Assets and models}
\label{sec:supp-assets}

The room and its furniture are modeled in house at the sizes of the room's measured floor plan, with one CC0 wood texture from Poly Haven~\cite{polyhaven}, and each handled object is built in house by a script at its measured size, with textures from our own photographs of it. Each avatar is built with MPFB2~\cite{mpfb2}, the MakeHuman add-on for Blender, from the MakeHuman base mesh~\cite{bastioni2008ideas} with its stock T-shirt, trousers and short hair, released under CC0 1.0. Every pretrained model is a public checkpoint run as released, namely YOLOX-m~\cite{ge2021yolox} trained on COCO and Human-Art~\cite{ju2023humanart} for person detection, RTMPose-m~\cite{jiang2023rtmpose} trained on Body7 (AI Challenger, COCO, CrowdPose, MPII, sub-JHMDB, Halpe and PoseTrack18, combined in the RTMPose release) for body keypoints, RTMW-l~\cite{jiang2024rtmw} for hand keypoints and SAM~2.1 Hiera-B+~\cite{ravi2024sam2} for object masks, and none of these training sets contains CMU Panoptic or Shelf. CMU Panoptic, which its authors make freely available for non-commercial and research purposes, and Shelf serve only to evaluate the pipeline.

\paragraph{Contact test.} A held frame lies between the labelled pickup and put-down, with the object reconstructed at least 1\,cm above its support (12,667 frames, 12,318 of them scorable for the observed hands, the fixed grip and the shifted hands). In each setting, the force solve finds non-negative contact forces inside eight-sided friction pyramids at the hand points touching the object, and succeeds when they leave less than 10\% of the object's weight in force, and of its weight times its half-diagonal in torque, unexplained. A frame agrees with physics when the solve succeeds in at least half of 64 settings (16 for each control), drawn uniformly over the object's mass range, its friction coefficient (from 0.3 or 0.4 up to 1.0 by material, and 0.5 to 1.2 for the racket's foam grip) and reconstruction error (object pose 5\,mm and 2 degrees, bone lengths 5\%, each hand keypoint by its triangulation residual), and when the hand sinks into the object no deeper than twice the recording's leave-one-camera-out hand error (median error 13.7\,mm), a limit kept between 10 and 30\,mm (median limit 27.4\,mm) and set before scoring. With mass ranges widened from an empty to a full container, the observed hands explain 70.2\%. At fixed depths of 10, 20, 30 and 40\,mm, the observed hands explain 14.4, 56.5, 72.9 and 78.7\% of the held frames, the fixed grip 1.8, 18.5, 27.2 and 37.1\%, and the shifted hands at most 2.7\%. Above a recording's own limit, points deeper than that limit still supply no force, so the 30 and 40\,mm values are lower bounds. On a synthetic carry of the candy jar with known contact, run through the same triangulation, object fit and force solve with 2\,px keypoint noise in our eight cameras, the true hands explain all 78 held frames, while the hands shifted by 0.5\,s and the fixed grip explain none. With an object pose error of 8\,mm, 5 degrees of yaw and 3 of tilt added, the true hands explain 66\% at the recording's limit (16.8\,mm), 3\% at 10\,mm and 87\% at 20\,mm, which suggests that the low share at small depths in \cref*{fig:quant}b reflects object pose error rather than wrong contact. In the force solve alone, hands moved 3\,cm off the surface explain none of 147 held frames. The per-hand forces printed in \cref*{fig:teaser}a (0.0 and 11.9\,N) and \cref*{fig:method}e (4.2 and 5.5\,N) are outputs of this force solve on the reconstructed hands and the object's motion: at the frame shown, each is the median, over the settings in which the solve succeeds, of that hand's total in the smallest contact forces that meet the same limits. The colours on the hands, in kPa, come from a simpler contact model that spreads the normal force needed to hold the object, at one assumed mass and friction coefficient, over the hand surface within 12\,mm of the object.

\section{People on Panoptic, every scoring variant}
\label{sec:supp-panoptic}

On Shelf~\cite{belagiannis2014shelf}, the pipeline runs on all five views with the projection matrices shipped with the dataset, and frames 300 to 600 are scored as the mean PCP of actors 1 to 3 at $\alpha = 0.5$ with the official mapping from COCO keypoints to Shelf joints. RPT's 13 joints are Panoptic's 15 without the neck and the body center. The pipeline runs with its identity setting for crowded scenes, which keeps every frame of a 2D track as one person. The reconstructed first-person camera sits a median 12.4\,mm from the ground-truth eye midpoint. It matches the facing direction of Panoptic's face landmarks, reconstructed apart from the body, as closely as the ground-truth camera (median 15.0 against 15.9 degrees, a comparison fixed in advance), which suggests that reconstruction points each first-person view as well as ground truth would. The four sequences are 160906\_pizza1, 160422\_haggling1, 160906\_ian5 and 160906\_band4, seen by HD cameras 3, 6, 12, 13 and 23 and scored on every 12th frame (2,580 frames, 8,797 people), and recall counts the people whose nearest prediction lies within 500\,mm MPJPE. COCO's 17 keypoints map to Panoptic's 15 joints directly, with the neck and body center as the midpoints of the shoulders and of the hips. RPT~\cite{bermuth2025rpt} triangulates online, each frame from its 2D detections and the previous frame's poses, while our pipeline refines each whole track offline. Each variant is scored with the official VoxelPose code with joints marked as lost filled along the person's track (the numbers of \cref{tab:twin}), left out of the person's mean, or left in (\cref{tab:supp-panoptic}); triangulating each frame alone, before the temporal stage, places joints at 17.5\,mm with 58.7\% recall, and the temporal stage trades a few millimetres for covering every frame. Per joint, with lost joints left out of the mean (23.41\,mm, 5.7\% of the matched people's visible joints lost), the shoulders are at 16.5 and 21.0\,mm, the elbows at 17.5 and 15.8\,mm and the wrists at 18.5 and 15.8\,mm (left and right), against 30.3 to 36.9\,mm at the hips and body center, where the COCO and Panoptic joint definitions differ, and 28.5 to 32.5\,mm at the knees and ankles. In the primary scoring, 7,696 of the 132,255 joints of the evaluated predictions (5.8\%) are filled along the person's track.

\begin{table}[h]
  \centering
  \caption{\textbf{CMU Panoptic, every scoring of lost joints.} Five HD views, four sequences pooled, 15 joints, identity setting for crowded scenes.}
  \label{tab:supp-panoptic}
  \small
  \setlength{\tabcolsep}{3pt}
  \fitwidth{%
  \begin{tabular}{@{}lcccccc@{}}
  \toprule
  Lost joints & MPJPE (mm) & Recall (\%) & AP25 & AP50 & AP100 & AP150 \\
  \midrule
  Filled along the track & 25.42 & 99.69 & 46.6 & 93.6 & 99.0 & 99.3 \\
  Left out of the mean & 23.41 & 99.65 & 56.1 & 95.9 & 98.9 & 99.2 \\
  Left in & 23.45 & 58.44 & 26.3 & 44.1 & 45.3 & 45.6 \\
  \bottomrule
  \end{tabular}%
  }
\end{table}

\section{Learners}
\label{sec:supp-learners}

\paragraph{Choose and place.} The learner of \cref{tab:real} reads frozen DINOv2 ViT-S/14 tokens of the 392$\times$224 image, taken 1 to 2\,s before the pickup, with an instruction that names the object and the destination. Each task object visible in the image is scored from the patch tokens in a $k\times k$ window around its projected position, attention-pooled with the instruction as the query, together with the CLS token, learned embeddings of the named object and the destination area, and the object's position relative to the camera. A softmax over the visible objects is trained with cross-entropy, and $k$ is chosen among 1, 3 and 5 by four-fold cross-validation on the training recordings, giving 3 for the person's views alone and 1 with the re-renders. The put-down head attends over the CLS token and the 2$\times$2 average-pooled patch tokens, together with the camera's floor position and heading, and regresses the put-down point in the room frame. Both heads have width 128, four-head attention and dropout 0.1, keep a random 80\% of the image tokens in training, and are trained with AdamW (learning rate $10^{-3}$, weight decay 0.05, 100 warm-up steps, then cosine decay) for 1,500 steps of 128 frames, drawn uniformly over recordings and then over frames, with five seeds. The learner without an image is gradient-boosted trees on each object's position relative to the camera and to the other eight objects, its room position and distance to the training pickup spots, the camera pose and the instruction. The room-video learner of \cref{tab:real} has the same architecture, $k=1$, settings and seeds, and trains on the real frames of all eight room cameras over the same window frames of the same 38 recordings, with the same candidates, targets and instructions, keeping the 3,761 of 7,336 images in which the target is in view.

\paragraph{Two-person policies.} Each two-person policy maps a rendered view and the responder's own pose (or the initiator's 3D skeleton), with the candidate objects' positions in point to fetch, to the responder's action. The policies of \cref{tab:social,tab:supp-social} read frozen DINOv2 ViT-S/14 tokens of the 392$\times$224 render from a camera 1.2\,m high at the responder's position, facing their heading, together with the responder's own pose, with heads of the same form. In each fold, the number of training steps, and outside point to fetch also the head width, the number of input frames and the added recordings of the second session, are chosen by leave-one-team-out validation on the training teams among at most 12 settings fixed before training, and only then is the held-out team scored. The erased rows render the same views without the initiator.

\section{All four two-person tasks}
\label{sec:supp-social}

In drop and decide, the policy on the robot's rendered views decides right in 58\% [53, 62], 66\% [60, 71] and 79\% [74, 84] of the test recordings when trained on a quarter, a half and all of the training recordings of each fold (about 20, 40 and 79), and the same policy with the image blanked in 54\%, 54\% and 56\%. In drop and decide, the response most often recorded for each object on the training teams is the recorded response in every test recording, so `Objects only', which is told the object, scores 100\%, and the policy is scored on recognizing the object in the responders' rendered views.

Four people form the four two-person teams in a ring, each initiating in one team and responding in another. \Cref{tab:supp-social} extends \cref{tab:social} to the two other tasks: in \textit{greeting} the responder answers the initiator's greeting with a wave, handshake or hug, and in \textit{make way} they step out of the way of the initiator walking toward them, scored by collisions in the twin (lower is better). `Objects only' is always a handshake in greeting and standing still in make way. The last two rows read the response from the initiator's reconstructed 3D body alone: in greeting, a nearest-class-mean classifier on five hand features (fixed before scoring) and a logistic regression on the same features; in make way, a forecast of the walker from the pelvis velocity (fixed before scoring) and from the direction the body faces (chosen after scoring the first), each checked against the four candidate steps in the twin.

\begin{table}[h]
  \centering
  \caption{\textbf{All four two-person tasks.} Mean [95\% CI over recordings], with the numbers of test recordings in parentheses.}
  \label{tab:supp-social}
  \small
  \setlength{\tabcolsep}{4pt}
  \fitwidth{%
  \begin{tabular}{@{}lcc@{}}
  \toprule
  Responder & \twoline{Greeting (21),}{type of 3 $\uparrow$} & \twoline{Make way (33),}{collision $\downarrow$} \\
  \midrule
  Chance & 33.3 & 54.5 \\
  Objects only & 61.9 & 54.5 \\
  VLM, zero-shot & 33.3 [14.3, 52.4] & 54.5 [36.4, 69.7] \\
  Policy, robot view & 54.3 [34.3, 74.3] & 53.9 [39.4, 68.5] \\
  \quad initiator erased & 44.8 [24.8, 64.8] & 60.6 [44.9, 75.8] \\
  Initiator's 3D body, first rule & 38.1 [19.0, 57.1] & 54.5 [36.4, 69.7] \\
  Initiator's 3D body, second rule & 57.1 [38.1, 76.2] & 42.4 [27.3, 60.6] \\
  \bottomrule
  \end{tabular}%
  }
\end{table}

\section{Pointing ray}
\label{sec:supp-ray}

The ray of \cref{tab:social} runs from the shoulder through the wrist of the arm that the labels mark as pointing, over the frames of each recording's labelled pointing window. In every fold it was chosen over an elbow-to-wrist ray on the three training teams (55 to 62\% against 40 to 47\%) before any test recording was scored. With the four teams resampled, then the recordings within each drawn team, its gain over the objects alone has a 95\% CI of 8.0 to 42.9 points (\cref{tab:supp-teams}).

The window of each recording opens at the pointing onset and closes once the responder's pelvis has moved 0.30\,m from where it stood at the onset, and at the latest 1.0\,s before the responder's reach. On the 52 test recordings, 31 windows close when the responder's pelvis has moved 0.30\,m and 21 close 1.0\,s before the reach, with the pelvis still within 0.30\,m; a window lasts a median 0.80\,s (interquartile range 0.50 to 1.52\,s), and the reach follows its end by a median 1.37\,s and at least 1.00\,s. Every frame the ray reads precedes the responder's reach.

The learned ray rotates this ray $d_0$ by $R=\exp(\hat\omega)$. A perceptron with two hidden layers of 64 units predicts $\omega$, with its last layer initialized to zero so that training starts from the fixed ray. Its 44 inputs are $d_0$ and ten upper-body keypoints (nose, eyes, ears, shoulders, pointing elbow and both wrists) relative to the pointing shoulder $o$ in the initiator's body frame, with flags for missing keypoints and the pointing side. Each object $c$ scores $-\angle(Rd_0, c-o)/\tau$ with a learned temperature $\tau$ (10 degrees at the start). The loss is the cross-entropy of the object the responder brought, in each window frame, plus $\lambda\lVert\omega\rVert^2$, trained with AdamW (learning rate $5\times10^{-4}$, weight decay 0.05, batch 64, 50 warm-up steps). The step count (300, 800 or 1,500) and $\lambda$ ($10^{-1}$ or $10^{-3}$) are chosen in each fold by leave-one-team-out validation on the three training teams, a recording chooses the object with the smallest mean predicted angle over its window, and the reported rate averages five seeds. This rotation of the shoulder-to-wrist line, predicted from the initiator's upper-body keypoints and learned only from what the responders brought on the training teams, with no target annotation, also beats the objects alone, at 47.3\% (95\% CI of the gain 0.4 to 28.8).

\section{Point-to-fetch labels}
\label{sec:supp-fetch-labels}

The label of each point-to-fetch recording is the object that left the table between the first frame and the hand-over, read from two room cameras. Takes were recorded in blocks of five named after one planned object, 15 to 25\,s apart, and the brought object is the named one in 20 of the 52 test recordings, in all 11 of one team and in 9 of 41 of the other three (5 of 14, 2 of 11 and 2 of 16). In the 32 others, the initiator's shoulder-to-wrist ray picks the brought object in 15 and the named one in 4 (difference 34.4 points, 95\% CI 9.4 to 56.2, exact sign test $p = 0.019$) and points closer to the brought object in 26, while the objects alone and the zero-shot VLM pick the brought object in 7 and 8. Against the named object, the ray scores 36.5\% over all 52 recordings, against 32.7\% for the objects alone. This suggests that the initiators pointed at the object their partner brought rather than at the one the block was named after.

\section{Agent-written controllers, all runs}
\label{sec:supp-agent}

\paragraph{Task.} The agent is told that four identical boxes (0.36 by 0.09 by 0.13\,m, 0.6\,kg) stand on a low table whose top is at 0.33\,m and that the person points at one of them, and it must fetch that box, that is, commit to it, walk to it, pick it up, carry it to the person and hold it out to them, without falling and without touching the person. The right box is the one at the spot where the object that the recorded responder brought stood. The robot starts where the recorded responder stood when the pointing began, facing the initiator, in 35 of the 52 recordings, and otherwise at the nearest spot clear of furniture and 0.6\,m from the initiator (at most 0.85\,m away), with a further 0.1\,m and 10 degrees drawn per trial. The initiator plays from 0.2\,s before the pointing, at 0.9 to 1.1 times the recorded speed, into their quietest 1.2\,s before the hand-over, which then plays back and forth while the robot fetches.

\paragraph{Checker.} From the true simulator state, an episode of at most 45\,s succeeds when the first box the controller commits to is the right one; that box is held at least 5\,cm above its rest height, touching only the robot, for 0.5\,s; it is then held with its centre within 0.62\,m of the person's nearer shoulder and within 45 degrees of where the person faces, moving slower than 3\,cm/s, with the pelvis above 0.6\,m and without touching the person, for 1.0\,s; the robot never falls (pelvis below 0.35\,m, pelvis tilt above 45 degrees, or a link other than the feet on the floor); neither the robot nor a box it has touched ever touches the person; and the other three boxes move less than 2\,cm.

\paragraph{Inputs and commands.} Every 20\,ms the controller reads its joint positions, velocities and torques, its gripper states, the IMU, drifting odometry, the furniture map, and the person's 3D keypoints and the boxes' poses as seen by a modeled forward-looking head camera (100 degree horizontal field of view, pitched 15 degrees down, 15\,Hz, 66\,ms latency; keypoints with correlated noise of a few centimetres and 10\% dropout, boxes with about 5\,mm and 2 degrees of noise and a fixed offset per episode). It commands GR00T's walking velocity, pelvis height and torso orientation, 14 arm joint targets, the two grippers and the box it commits to, and can run inverse kinematics on a model of the robot and the furniture without boxes or people. An audit refuses code that accesses files, the network or processes, loads models or inspects the simulator.

\paragraph{Runs.} The prompt states the goal, points to this interface and to read-only reference code, names the partners and the one test command, and asks the agent to keep improving the success rate until the budget of 400 episodes and 5 hours is used, to keep a change log and never to read the simulator state or files outside its folder. Every run starts from the same example controller $\pi_0$, and the eight runs used 364 to 400 episodes and 0.9 to 1.4 hours. The test recordings were absent from the development machine during every run. All eight frozen controllers detect an extended pointing arm, cast a ray from the shoulder through the wrist, commit to the box closest to that ray, plan a stance with inverse kinematics, pinch the box from above, lift it and carry it to a point in front of the person. Runs 1 and 2 of each set were made first and runs 3 and 4 later on the same day, with the same agent, prompt, start file, budget and test, and \cref{tab:supp-agent} lists every run; a first attempt at runs 3 and 4 stopped at its first simulated episode when the machine ran out of memory, before any controller was written, and was restarted unchanged on a larger machine. $\pi_0$ was run unchanged on the same 123 test episodes. It commits to a box only after a hand-set pointing test passes and has no deadline, so in 49 episodes it names no box before the 45\,s limit, and the checker scores these as a wrong choice; in the other 74 it commits a median 1.39\,s in, on about one keypoint frame, and is right in 20 (27.0\%, chance level), which gives 16.3\% over all 123. The eight controllers, which wait for an extended pointing arm and name a box by a deadline, commit in 121 to 123 episodes each, a median 3.5 to 8.4\,s in, and are right in 36 to 52\% of their commits. Reproducing \cref{tab:supp-agent} from the frozen controller files needs no language model. Over $\pi_0$, the eight controllers gain 29.6, 19.8 and 4.2 points in right box chosen, right box lifted and full fetch (95\% CIs 17.7 to 41.2, 11.6 to 29.0 and 1.3 to 8.4).

The coding agent also wrote four controllers against a scripted pointing partner instead of the recorded people, with the same budget; the partner has the body of the person of the 11 training recordings, stands 1 to 3\,m from a randomly chosen box and points a straight arm at it for 1.5\,s, and all eight controllers and $\pi_0$ were tested on the same 123 episodes (\cref{tab:supp-agent}). The two sets choose the right box equally often (45.5 and 46.1\%). Given the right box, the controllers written against recorded people lift it in 128 of 224 episodes and those written against the scripted partner in 67 of 227, the two highest lifters were written against recorded people and the two lowest against the scripted partner, and the difference in lift over all episodes, 26.0 against 13.6\% (\cref{tab:supp-agent}), of 12.4 points (95\% CI 0.2 to 25.6) ranks fifth among the 70 ways to split the eight runs into two sets of four (exact permutation $p = 0.071$). Over the 492 episodes of each set, recorded and then scripted, the first check an episode fails is the box choice in 268 and 265, the lift in 57 and 118, the presentation in 87 and 50, reaching the box in 28 and 40, a fall in 12 and 4, and contact with the person or another box moved in 11 and 3, and 29 and 12 episodes succeed.

\Cref{tab:supp-commit} lists, for each controller, how often it commits to a box and how often that box is the right one, and \cref{tab:supp-agent-people} splits the rates by test person: the controllers written against recorded people choose the right box in 46.4, 34.4 and 60.6\% of episodes and lift it in 23.2, 14.6 and 46.2\%, against 44.0, 44.8 and 50.8\% and 8.3, 18.2 and 13.6\% for those written against the scripted partner (chance 25\%).

\begin{table}[h]
  \centering
  \caption{\textbf{Commits and right commits.} For each controller, the test episodes in which it commits to a box (of 123), the right box among its commits (\%, 95\% CI over the 41 recordings resampled without grouping by person, as fixed in the plan of the last row of \cref{tab:supp-hash}, so the intervals differ slightly from \cref{tab:supp-agent}) and the median commit time.}
  \label{tab:supp-commit}
  \small
  \setlength{\tabcolsep}{3pt}
  \fitwidth{%
  \begin{tabular}{@{}llccc@{}}
  \toprule
  Written against & Run & Commits & Right among commits & Commit (s) \\
  \midrule
  Example controller $\pi_0$ & & 74 & 27.0 [14.3, 40.7] & 1.39 \\
  \midrule
  Recorded people & 1 & 123 & 47.2 [34.1, 60.2] & 4.96 \\
  Recorded people & 2 & 123 & 48.0 [35.0, 61.0] & 3.88 \\
  Recorded people & 3 & 123 & 42.3 [30.1, 55.3] & 3.52 \\
  Recorded people & 4 & 123 & 44.7 [32.5, 56.9] & 5.02 \\
  Scripted partner & 1 & 123 & 35.8 [23.6, 48.8] & 8.42 \\
  Scripted partner & 2 & 121 & 47.9 [34.4, 61.5] & 5.02 \\
  Scripted partner & 3 & 123 & 49.6 [36.6, 62.6] & 4.40 \\
  Scripted partner & 4 & 123 & 52.0 [39.8, 64.2] & 6.22 \\
  \midrule
  All eight & & 982 of 984 & 45.9 & \\
  \bottomrule
  \end{tabular}%
  }
\end{table}

\begin{table}[h]
  \centering
  \caption{\textbf{Agent-written controllers by test person.} Right box chosen and right box lifted (\%) for each of the three test people (14, 16 and 11 recordings, three trials each), pooling the four runs of each set and all eight runs, with 95\% CIs over that person's recordings. Chance for the right box is 25\%.}
  \label{tab:supp-agent-people}
  \small
  \setlength{\tabcolsep}{2.5pt}
  \fitwidth{%
  \begin{tabular}{@{}llccc@{}}
  \toprule
  Written against & & Person 1 & Person 2 & Person 3 \\
  \midrule
  Recorded people & chosen & 46.4 [31.0, 63.7] & 34.4 [18.8, 51.0] & 60.6 [42.4, 77.3] \\
   & lifted & 23.2 [14.9, 35.7] & 14.6 [6.2, 24.0] & 46.2 [32.6, 61.4] \\
  Scripted partner & chosen & 44.0 [24.4, 64.9] & 44.8 [26.6, 63.0] & 50.8 [32.6, 69.7] \\
   & lifted & 8.3 [3.6, 13.7] & 18.2 [9.9, 27.1] & 13.6 [7.6, 19.7] \\
  All eight & chosen & 45.2 [29.8, 61.9] & 39.6 [25.0, 54.4] & 55.7 [39.4, 72.0] \\
   & lifted & 15.8 [10.1, 24.1] & 16.4 [8.9, 24.2] & 29.9 [20.5, 39.8] \\
  Example $\pi_0$ & chosen & 14.3 [4.8, 26.2] & 16.7 [2.1, 33.4] & 18.2 [0.0, 36.4] \\
   & lifted & 0.0 & 0.0 & 0.0 \\
  \bottomrule
  \end{tabular}%
  }
\end{table}

\begin{table}[h]
  \centering
  \caption{\textbf{All eight agent-written controllers and the example controller they started from, on people they never met.} Rates (\%) with 95\% CIs from 10,000 bootstrap resamples: for each controller, the 41 test recordings are resampled within each person, with a recording's three trials kept together; for the set means, the four runs of each set are resampled and then the recordings.}
  \label{tab:supp-agent}
  \small
  \setlength{\tabcolsep}{3pt}
  \fitwidth{%
  \begin{tabular}{@{}llccc@{}}
  \toprule
  Written against & Run & Right box chosen & Right box lifted & Full fetch \\
  \midrule
  Example controller $\pi_0$ & & 16.3 [8.1, 25.2] & 0.0 [0.0, 0.0] & 0.0 [0.0, 0.0] \\
  \midrule
  Recorded people & 1 & 47.2 [35.0, 60.2] & 28.5 [19.5, 38.2] & 5.7 [1.6, 10.6] \\
  Recorded people & 2 & 48.0 [35.8, 60.2] & 38.2 [27.6, 48.8] & 12.2 [5.7, 19.5] \\
  Recorded people & 3 & 42.3 [29.3, 55.3] & 20.3 [12.2, 29.3] & 3.3 [0.0, 6.5] \\
  Recorded people & 4 & 44.7 [33.3, 56.1] & 17.1 [8.9, 26.0] & 2.4 [0.0, 5.7] \\
  Scripted partner & 1 & 35.8 [23.6, 48.8] & 18.7 [11.4, 26.8] & 6.5 [2.4, 11.4] \\
  Scripted partner & 2 & 47.2 [34.1, 60.2] & 21.1 [13.0, 30.1] & 3.3 [0.0, 7.3] \\
  Scripted partner & 3 & 49.6 [36.6, 61.8] & 12.2 [6.5, 17.9] & 0.0 [0.0, 0.0] \\
  Scripted partner & 4 & 52.0 [39.8, 64.2] & 2.4 [0.0, 4.9] & 0.0 [0.0, 0.0] \\
  \midrule
  Recorded people & mean & 45.5 [35.0, 56.1] & 26.0 [15.9, 37.6] & 5.9 [1.6, 12.2] \\
  Scripted partner & mean & 46.1 [33.3, 59.1] & 13.6 [5.3, 22.4] & 2.4 [0.0, 6.3] \\
  All eight & mean & 45.8 [36.0, 56.0] & 19.8 [11.6, 29.0] & 4.2 [1.3, 8.4] \\
  \bottomrule
  \end{tabular}%
  }
\end{table}

\section{Physical humanoid}
\label{sec:supp-real-robot}

The physical trials run on a Unitree G1 EDU humanoid in a building and setup that no recording saw, chosen to test how the policy holds outside the captured room. The robot runs the same policy as in the twin and reads the live person from its own head camera. In point to fetch, three boxes stand in front of the robot, and a trial succeeds when the robot picks up the big box that the person points at (2 of 5 trials). In greeting, a trial succeeds when the robot greets back with its hand raised above the shoulder and moving (5 of 5 trials).

\paragraph{A scripted controller with the robot's own hands.} In an earlier version of the fetch task in the twin, a coding agent wrote a scripted controller for the G1 with its own hands (phases with inverse kinematics and joint PD, nothing learned) that squeezes a 0.36 by 0.09 by 0.13\,m box of 0.6\,kg from a table raised to 0.86\,m and presents it to the replayed person who pointed at it. Judged by a frozen gate checker, it passes every gate in 6 of 6 runs from the nominal start and five jittered starts, and in 12 of 27 runs over nine single-factor changes of the box's size, mass, friction and angle and of the table's height.

\section{Robot cameras}
\label{sec:supp-cameras}

We test each input from (a) the person's own view, (b) a robot camera at 1.2\,m that follows the person's path, and (c) a robot camera at 1.2\,m and (d) a camera at 1.6\,m at a random free spot 1.5 to 3.5\,m from the target in any direction, turned 10 to 35 degrees away from it, with the person left out of views (b) to (d). Views (c) and (d) share one standpoint per input frame, drawn with a seed fixed per recording and frame: a point 1.5 to 3.5\,m from the target's pickup point in a uniformly random direction, at least 0.20\,m from the walls and furniture and 0.25\,m from each of the nine objects, with the camera turned toward the target and then by a random 10 to 35 degrees to either side. The camera sits at 1.2\,m in (c) and 1.6\,m in (d), pitched 25 degrees down, with the same 392 by 224 pinhole camera (60 degree vertical field of view) as the person's view. A standpoint is kept when the target projects at least 10 pixels inside both images with a clear line of sight, and among up to 400 draws the first that also shows at least two other candidates in (c) is used. The re-renders around the object that train the learner are drawn by the rule of view (d) on the training frames of the training recordings. Views (b) to (d) draw the room and the nine objects but not the person. The learner without an image takes each candidate's position relative to the camera, its neighbours among the nine, the camera pose, the instruction and its distance to the training pickup spots. In the test scenes of the two other demonstrators, the named object and the other candidates have as many neighbours within 0.8\,m (2.62 against 2.57) and lie a median 0.175 and 0.158\,m from the nearest training pickup spot.

\section{Scaling on every frame}
\label{sec:supp-scaling}

\Cref*{fig:quant} scores camera (c) on the frames 1 to 2\,s before the pickup in which the named object covers at least 200 pixels, a frame rule fixed before these models were trained (15 of the first demonstrator's 20 test recordings). On the two other demonstrators, from the person's own viewpoint, the person's views alone already beat the learner without an image by 16.8 points (95\% CI 7.3 to 26.4), which suggests that each rendered view trains a learner for cameras near it. On the first demonstrator's 200\,px test frames from camera (c), the learner trained on the re-renders alone reaches 72.8\%, and adding the person's views raises it to 84.7\% (difference 11.9 points, 95\% CI 2.8 to 22.6, higher on 11 of the 15 recordings). The same learner, trained on the same views without the object positions, the camera pose and the whole-image token, scores each candidate only from the image patch around its projected position and the instruction, and chooses the named object in 96.6\% [93.3, 99.1] of these frames, 39.6 points above the learner without an image (95\% CI 24.2 to 55.3), which suggests that the image patch, not the positions, carries the choice. \Cref{tab:supp-scaling} also scores the same frozen models on every frame of that window (20 recordings). The last row takes, among the objects at the distance and bearing at which the camera is placed from the target, the one nearest a pickup spot of the training recordings; on the two held-out demonstrators of \cref{tab:real} it reaches 44.6\%, against 76.2\% for the learner with re-renders. We attribute the image-free learner's 45.8\% to where camera (c) stands around the target: the pickup-spot rule above, fixed in advance, reaches 44.6\%, 31.6 points below the image learner (95\% CI 20.9 to 42.0), while the named objects sit no nearer training pickup spots than the others (median 0.175 against 0.158\,m). In that test, choosing the named object is what decides success, since given that object the put-down lands inside the instructed area in 98.6\% of these episodes.

\begin{table}[h]
  \centering
  \caption{\textbf{Scaling on every frame.} Simulated choose-and-place success (\%) from camera (c) on the first demonstrator's test recordings, mean [95\% CI]. \Cref*{fig:quant}c plots the third no-image row.}
  \label{tab:supp-scaling}
  \small
  \setlength{\tabcolsep}{3pt}
  \fitwidth{%
  \begin{tabular}{@{}lcc@{}}
  \toprule
  Learner & Every frame & 200\,px frames \\
  \midrule
  Person's views and re-renders, 8 demonstrations & 23.7 [16.0, 32.1] & 32.8 [23.9, 42.6] \\
  \quad 16 demonstrations & 43.6 [31.6, 55.6] & 61.3 [50.3, 71.6] \\
  \quad 32 demonstrations & 61.9 [46.3, 76.6] & 81.8 [67.1, 92.8] \\
  \quad 38 demonstrations & 62.7 [45.9, 78.0] & 84.7 [69.6, 95.5] \\
  No image, learner trained like the image model & 33.3 [18.1, 49.4] & 38.2 [22.0, 56.2] \\
  No image, learner trained on the tested camera & 49.6 [35.5, 63.7] & 53.7 [39.8, 67.4] \\
  No image, nearest a fixed point ahead of the camera & 32.0 [24.1, 40.0] & 37.1 [26.8, 46.5] \\
  No image, nearest a training pickup spot & 67.9 [52.5, 82.2] & 64.7 [47.8, 81.2] \\
  \bottomrule
  \end{tabular}%
  }
\end{table}

\section{Tests fixed in advance}
\label{sec:supp-prereg}

\begin{table*}[t]
  \centering
  \caption{\textbf{When each test was fixed.} UTC times in 2026 and the first 12 hex digits of sha256 hashes recorded at that time.}
  \label{tab:supp-hash}
  \small
  \setlength{\tabcolsep}{2pt}
  \fitwidth{%
  \begin{tabular}{@{}lll@{}}
  \toprule
  Test & Fixed (UTC) & Recorded hashes \\
  \midrule
  Twin, two other demonstrators (\cref{tab:real}) & 10-09 19:15:37 & frozen choices 1f4309f12a75, learner 24fa80dee2ae, report 9c964d70915c \\
  Real frames, learners (\cref{tab:real}) & 11-16 06:30:26 & 76 files incl.\ every scoring script \\
  Real frames, VLM (\cref{tab:real}) & 11-16 17:12:35 & plan c52004c17dbc, run 0163d1a952e0 \\
  Real frames, room-video learner (\cref{tab:real}) & 11-16 17:21:32 & plan c52004c17dbc, train 329d112b0d94, score f0992f90749d \\
  Two-person policies (\cref{tab:social}) & 10-07 07:31:38 & protocol f2b232bdec13, test lists 51c16d5e04bc \\
  Pointing against plan (\cref{sec:supp-fetch-labels}) & 11-16 17:12:46 & plan dd6750970d20 \\
  Real frames by people (\cref{tab:supp-real-people}) & 11-16 21:48:17 & plan 3ff32c244357 \\
  Agent runs 1 and 2 (\cref*{sec:exp-sim}) & 11-16 07:13:37 & test manifest f7d7ea226c56 and frozen controllers \\
  Agent runs 3 and 4 (\cref*{sec:exp-sim}) & 11-16 13:12:43 & test manifest f7d7ea226c56 and frozen controllers \\
  Example controller $\pi_0$ (\cref*{sec:exp-sim}) & 11-16 17:24:30 & test manifest f7d7ea226c56, controller 53fb7fefbd8a \\
  Hand contact (\cref*{sec:exp-twin}) & 11-16 04:49:19 & settings c8b4c733783b \\
  Face landmarks (\cref{sec:supp-panoptic}) & 11-16 09:11:56 & plan addendum written before the metric \\
  Intervals over teams and people (\cref{tab:supp-teams}) & 11-22 02:14:07 & plan 68e5b0d895a6 \\
  \bottomrule
  \end{tabular}%
  }
\end{table*}

The tests of \cref{tab:supp-hash} ran after their plan, their models or rules and their scoring code were fixed, and the table lists when each was fixed and the sha256 hashes recorded at that time. The plans of the two analyses of the point-to-fetch recordings by plan and by people were written after their main rows had been counted, and they say so. The primary comparison fixed in advance is camera (c) on the two other demonstrators, 76.2\% for the learner with re-renders against 45.8\% for the learner without an image (difference 30.4 points, 95\% CI 19.4 to 41.2, higher on 41 of the 57 recordings), and 22.7 and 39.0 points on each demonstrator (\cref{tab:supp-demonstrators}). Four further analyses followed the main results: the pointing against the plan (15 against 4, \cref{sec:supp-fetch-labels}), the real frames split by people (\cref{tab:supp-real-people}), the second make-way rule (\cref{tab:supp-social}) and the learners scored at the room cameras' poses on the two other demonstrators (51.8 against 17.1\%, \cref{sec:supp-real}). The main paper reports this last analysis because the room cameras' fixed poses hide where the target is, while camera (c)'s placement around the target alone lets the learner without an image reach 45.8\% (\cref{sec:supp-scaling}). The protocol of the twin test on two other demonstrators (\cref{tab:real}) was written on 9 October 2026 at 18:50 UTC, before its test scenes were built, and states that every row is reported. It fixes the test recordings (the 57 of the 65 usable single-person pick-and-place recordings of the two other demonstrators that have an input frame, with 1,260 frames), the frames (every frame 1 to 2\,s before the pickup with a valid head pose, with no pixel filter), the models, settings and seeds (trained on the first demonstrator and frozen on 6 October), the primary comparison (the learner with re-renders minus the learner without an image, from camera (c), both demonstrators pooled) and the secondary rows (cameras (a) and (d), the pickup-spot rule, the person's views alone and each demonstrator separately). The scene seeds were recorded at 19:01 UTC, the hashes of the scoring code and of the frozen model and learner choices at 19:15 UTC, and the single test run followed at 19:16 to 19:20 UTC. The frozen training jobs were rerun unchanged, since their weights had not been kept, and on the first demonstrator's test frames the rebuilt image and no-image learners reproduce every stored choice and the learner on the person's views 98.0\% of them.

\section{Intervals over teams and people}
\label{sec:supp-clusters}

The two-person recordings come from four two-person teams, and \cref{tab:supp-teams} gives the headline two-person comparisons with intervals that resample the teams as well as the recordings: the four teams are drawn with replacement, then recordings within each drawn team (10,000 resamples), in an analysis fixed and hashed before it was computed. \Cref{tab:supp-demonstrators} gives every row of the twin test's protocol for each of the two other demonstrators, and \cref{tab:supp-agent-people} the agent-written controllers on each test person. Pooled over both demonstrators (57 recordings), the learner with re-renders leads the learner without an image by 30.4 points from camera (c), the primary row (95\% CI 19.4 to 41.2), by 23.1 from camera (a) (10.5 to 35.7) and by 33.1 from camera (d) (22.2 to 43.8). It leads the pickup-spot rule by 31.6 and 34.5 points from cameras (c) and (d) (20.9 to 42.0 and 24.4 to 44.4) and the person's views alone by 40.7 points from camera (c) (34.5 to 46.9).

\begin{table}[h]
  \centering
  \caption{\textbf{Intervals with teams resampled.} Headline two-person comparisons (\%, differences in points) with 95\% CIs over recordings, as in the main tables, and over teams, then recordings.}
  \label{tab:supp-teams}
  \small
  \setlength{\tabcolsep}{3pt}
  \fitwidth{%
  \begin{tabular}{@{}lccc@{}}
  \toprule
  Comparison & Value & Over recordings & Over teams \\
  \midrule
  \multicolumn{4}{@{}l}{\textit{Real frames (44 recordings)}} \\
  Learner on twin renders & 43.9 & [41.1, 46.7] & [36.7, 49.5] \\
  \quad minus room video, held-out camera & +7.4 & [+4.2, +10.3] & [+3.1, +10.6] \\
  \quad minus the same, all eight cameras & +4.7 & [+1.5, +7.8] & [$-$0.9, +10.1] \\
  \quad minus VLM, zero-shot & +12.7 & [+8.7, +16.5] & [+0.9, +21.5] \\
  \quad minus no image & +12.6 & [+8.7, +16.2] & [+2.2, +19.5] \\
  \quad minus person's views & +12.6 & [+8.8, +16.4] & [+2.1, +22.4] \\
  \multicolumn{4}{@{}l}{\textit{Point to fetch (52 recordings)}} \\
  Initiator's 3D arm, fixed ray & 57.7 & [44.2, 71.2] & [42.3, 75.0] \\
  \quad minus objects only & +25.0 & [+7.7, +40.4] & [+8.0, +42.9] \\
  \quad minus VLM, zero-shot & +25.0 & [+7.7, +42.3] & [+1.9, +48.0] \\
  \multicolumn{4}{@{}l}{\textit{Drop and decide (98 recordings)}} \\
  Policy, robot view & 78.9 & [73.7, 84.0] & [69.3, 88.4] \\
  \quad minus chance & +28.9 & [+23.7, +34.0] & [+19.3, +38.4] \\
  \bottomrule
  \end{tabular}%
  }
\end{table}

\begin{table}[h]
  \centering
  \caption{\textbf{Twin test on each of the two other demonstrators.} Simulated choose-and-place success (\%), mean [95\% CI over recordings], from camera (c) unless a row names camera (a) or (d), with every row for each demonstrator fixed in the protocol before the test ran.}
  \label{tab:supp-demonstrators}
  \small
  \setlength{\tabcolsep}{3pt}
  \fitwidth{%
  \begin{tabular}{@{}lcc@{}}
  \toprule
  Learner & Demonstrator A (30) & Demonstrator B (27) \\
  \midrule
  No image & 50.7 [39.6, 61.6] & 40.4 [26.2, 55.0] \\
  Nearest a training pickup spot & 49.2 [37.7, 60.5] & 39.5 [27.9, 51.6] \\
  Person's views & 35.0 [27.9, 42.1] & 36.2 [26.8, 46.1] \\
  \quad + re-renders around the object & \textbf{73.4} [62.4, 83.0] & \textbf{79.4} [67.3, 89.8] \\
  Re-renders minus no image & +22.7 [+9.0, +36.5] & +39.0 [+21.7, +55.4] \\
  \quad camera (a) & +30.5 [+16.6, +44.7] & +15.0 [$-$6.4, +35.9] \\
  \quad camera (d) & +28.2 [+14.7, +41.5] & +38.6 [+21.4, +54.8] \\
  Re-renders minus pickup spot & +24.2 [+9.7, +38.8] & +39.8 [+25.1, +54.5] \\
  \quad camera (d) & +29.7 [+16.3, +43.2] & +39.8 [+25.3, +54.2] \\
  Re-renders minus person's views & +38.4 [+31.0, +45.3] & +43.2 [+32.9, +53.3] \\
  \bottomrule
  \end{tabular}%
  }
\end{table}

\section{Real frames}
\label{sec:supp-real}

\begin{table*}[t]
  \centering
  \caption{\textbf{Real frames by room camera.} Choice of the named object (\%) among four real objects, mean [95\% CI].}
  \label{tab:supp-real-cam}
  \small
  \setlength{\tabcolsep}{3pt}
  \fitwidth{%
  \begin{tabular}{@{}lcccc@{}}
  \toprule
  Learner & Camera 2 & Camera 4 & Camera 6 & Camera 7 \\
  \midrule
  VLM, zero-shot & 37.3 [34.0, 40.6] & 34.5 [30.7, 39.0] & 16.7 [15.0, 18.2] & 25.0 [24.9, 25.0] \\
  Room cameras' real video & 38.5 [34.4, 42.6] & 64.3 [56.2, 72.5] & 23.5 [17.6, 30.0] & 36.0 [30.1, 41.9] \\
  \quad test camera held out & 36.4 [33.0, 39.7] & 64.9 [56.6, 73.2] & 22.9 [16.9, 29.5] & 25.8 [20.3, 31.4] \\
  Person's views & 34.5 [30.6, 38.3] & 48.3 [43.0, 53.7] & 26.9 [18.6, 35.4] & 21.6 [16.0, 27.7] \\
  \quad + re-renders around the object & 45.0 [38.5, 51.3] & 65.9 [58.1, 73.6] & 33.7 [26.3, 41.4] & 32.4 [25.6, 39.6] \\
  \bottomrule
  \end{tabular}%
  }
\end{table*}

The real-frame test takes every second frame of the 2\,s before the initiator starts pointing in the 44 point-to-fetch recordings whose pointing starts after their first frame (1,152 frames), in each room camera in which the named object is in view and covers at least 50 pixels, which happens in cameras 2, 4, 6 and 7. The table holds a water bottle, a cup, a backpack and a candy jar, whose positions are triangulated once per team from marks of each object's top in two or three room cameras (reprojection error at most 12.8\,px) and set on the table top. Each object is named in turn with each of the three destination areas (29,763 queries, chance 25\%). For the twin, the room is also rendered at the same calibrated camera poses and frames, where the learner with re-renders chooses the named object in 55.0\% of frames and the learner on the person's views alone in 39.6\%. Rendered the same way at the room cameras' poses, the pick-and-place recordings of the two other demonstrators (nine candidates, chance 11.1\%) give 51.8\% [44.2, 59.4] for the learner with re-renders, 33.8\% [27.8, 40.3] for the person's views alone (difference 18.0 points, 95\% CI 10.3 to 25.6) and 17.1\% [10.6, 24.4] for the learner without an image, refitted at the room cameras, over the 55 of the 57 recordings that keep a frame in which a room camera sees at least 50 visible pixels of the target. The learner without an image in \cref{tab:real} is refitted at the room cameras (31.3\%), and the one fitted for camera (c) scores 35.8\% [33.6, 37.9]. \Cref{tab:supp-real-cam} gives each room camera separately.

\paragraph{Reference methods.} Qwen2.5-VL-7B-Instruct sees the same 392$\times$224 frame and is asked, once per query with greedy decoding, to locate the object by its plain name and to output a bounding box, or none if the object is absent. Its choice is the object whose projected 3D centre is nearest the centre of its first box, and a query without a box earns a quarter. It gave a box for 19.7\% of the queries and chose the named object in 56.8\% of those. A second run, fixed in the plan before it ran, gives it the same view at twice the linear resolution (784$\times$448, four times the pixels the learners see): it then gives a box for 27.4\% of the queries, chooses the named object in 90.4\% of those, and scores 42.2\% [40.0, 44.6], against 43.9\% for the learner trained on twin renders (difference 1.7 points, 95\% CI $-2.8$ to 5.9). The learner trained on twin renders leads the room-video learner by 4.7 and 7.4 points, with the test camera among its training cameras and held out (95\% CIs 1.5 to 7.8 and 4.2 to 10.3). The room-video learner (\cref{sec:supp-learners}) is trained once per held-out camera on the other seven cameras (2,927 to 3,659 images, always covering all 38 recordings) and once on all eight. On 55 of the 57 pick-and-place recordings of the two other demonstrators, none of them seen in training by any learner (in the other two the named object never covers the 50 pixels the frame rule requires), where only the target is a real object among nine candidates (chance 11.1\%), the room-video learner with the test camera held out chooses the named object in 69.2\% [61.6, 76.4], against 38.6\% [31.2, 46.2] for the learner with re-renders, 28.7\% [22.3, 35.5] for the person's views alone and 17.1\% [10.6, 24.4] for the learner without an image, refitted at the room cameras. In these pick-and-place frames the target is the only one of the nine candidates that is physically present, as in the real frames the room-video learner is trained on, whereas the point-to-fetch frames above hold all four objects for real.

The learners were trained on the recordings of one demonstrator, who belongs to two of the four point-to-fetch teams (19 of the 44 recordings), and \cref{tab:supp-real-people} splits the recordings by whether that demonstrator appears in them.

\begin{table}[h]
  \centering
  \caption{\textbf{Real frames with and without the training demonstrator.} Choice of the named object (\%) among four real objects, mean [95\% CI], on the recordings of the two teams without the demonstrator whose recordings trained the learners and on those with that demonstrator.}
  \label{tab:supp-real-people}
  \small
  \setlength{\tabcolsep}{3pt}
  \fitwidth{%
  \begin{tabular}{@{}lcc@{}}
  \toprule
  Learner & Without (25) & With (19) \\
  \midrule
  No image & 32.1 [27.9, 36.2] & 30.2 [26.0, 34.6] \\
  VLM, zero-shot & 31.8 [29.0, 34.6] & 30.5 [28.2, 33.0] \\
  Room cameras' real video & 43.0 [38.6, 47.3] & 34.2 [31.3, 37.1] \\
  \quad test camera held out & 37.3 [33.7, 40.9] & 35.6 [32.2, 38.8] \\
  Person's views & 26.2 [24.9, 27.7] & 38.0 [36.0, 40.2] \\
  \quad + re-renders around the object & 46.2 [42.2, 49.8] & 41.0 [37.1, 44.4] \\
  \bottomrule
  \end{tabular}%
  }
\end{table}

\end{document}